\documentclass[10pt]{article} 
\usepackage[preprint]{tmlr}

\usepackage{amsmath,amsfonts,bm}

\def\eqref#1{equation~\ref{#1}}

\def\1{\bm{1}}

\def\vk{{\bm{k}}}

\def\vu{{\bm{u}}}

\DeclareMathAlphabet{\mathsfit}{\encodingdefault}{\sfdefault}{m}{sl}
\SetMathAlphabet{\mathsfit}{bold}{\encodingdefault}{\sfdefault}{bx}{n}

\DeclareMathOperator*{\argmin}{arg\,min}

\usepackage{hyperref}
\usepackage{url}
\usepackage{amsmath,amssymb,amsthm}
\usepackage{booktabs}
\usepackage{multirow}
\usepackage{array}
\newcolumntype{P}[1]{>{\raggedright\arraybackslash}p{#1}}   
\usepackage{placeins}
\usepackage{graphicx}
\usepackage{rotating}   
\usepackage{xcolor}
\usepackage{subcaption}
\usepackage{algorithm}
\usepackage{algorithmic}
\newenvironment{algsteps}[1][1]{\begin{algorithmic}[#1]}{\end{algorithmic}}
\graphicspath{{figures/}}
\usepackage{tikz}
\usepackage{pgfplots}
\pgfplotsset{compat=1.18}
\usetikzlibrary{calc,positioning,fit,backgrounds,decorations.pathreplacing,shapes.geometric,arrows.meta,shadows}
\usepgfplotslibrary{groupplots}

\definecolor{qcol}{HTML}{0F4D92}
\definecolor{vcol}{HTML}{B64342}
\definecolor{inkcol}{HTML}{4D4D4D}
\definecolor{refcol}{HTML}{767676}
\definecolor{gptcol}{HTML}{42949E}
\definecolor{llamacol}{HTML}{9A4D8E}
\definecolor{okcol}{HTML}{2E7D32}
\definecolor{nocol}{HTML}{C26A00}
\definecolor{vir0}{HTML}{440154}\definecolor{vir1}{HTML}{3B528B}\definecolor{vir2}{HTML}{21908C}
\definecolor{vir3}{HTML}{5DC963}\definecolor{vir4}{HTML}{FDE725}

\tikzset{
  fig/.style={font=\sffamily\small, line cap=round, line join=round},
  card/.style={draw=inkcol, line width=0.8pt, rounded corners=4pt, fill=white},
  card q/.style={card, draw=qcol, fill=qcol!6},
  card v/.style={card, draw=vcol, fill=vcol!6},
  card soft/.style={card, fill=inkcol!4},
  boxtitle/.style={font=\sffamily\bfseries\small},
  note/.style={font=\sffamily\footnotesize},
  flow/.style={-{Stealth[length=5pt,width=4pt]}, line width=0.9pt, draw=inkcol},
  ref line/.style={draw=refcol, line width=0.6pt, dash pattern=on 3pt off 2pt},
  bound line/.style={draw=refcol, line width=0.6pt, dash pattern=on 1pt off 1.5pt},
  badge/.style={circle, fill=inkcol, text=white, font=\sffamily\bfseries\scriptsize, inner sep=0pt,
                minimum size=13pt, draw=white, line width=1pt},
  icon/.style={line width=0.75pt, line cap=round, line join=round},
  keycap/.style={draw=#1, fill=white, line width=0.75pt, rounded corners=2pt},
  pics/server/.style={code={\begin{scope}[icon]
    \foreach \y in {-0.3,-0.09,0.12} {
      \filldraw[draw=#1, fill=#1!12, rounded corners=1.6pt] (-0.3,\y) rectangle (0.3,\y+0.18);
      \fill[#1] (-0.19,\y+0.09) circle (0.032);
      \draw[#1, line width=0.6pt] (0,\y+0.09) -- (0.19,\y+0.09);}
  \end{scope}}},
  pics/server/.default=inkcol,
  pics/model/.style={code={\begin{scope}[icon]
    \foreach \ya in {-0.13,0.13} \foreach \yb in {-0.25,0,0.25} {
      \draw[#1!55, line width=0.45pt] (-0.27,\ya) -- (0,\yb) -- (0.27,\ya);}
    \foreach \x/\y in {-0.27/-0.13, -0.27/0.13, 0.27/-0.13, 0.27/0.13}
      \filldraw[draw=#1, fill=white] (\x,\y) circle (0.075);
    \foreach \y in {-0.25,0,0.25} \filldraw[draw=#1, fill=#1!30] (0,\y) circle (0.075);
  \end{scope}}},
  pics/model/.default=inkcol,
  pics/lock/.style={code={\begin{scope}[icon]
    \draw[#1, line width=1.5pt] (-0.13,0) -- (-0.13,0.13) arc[start angle=180, end angle=0, radius=0.13] -- (0.13,0);
    \filldraw[draw=#1, fill=#1!15, rounded corners=2.5pt] (-0.24,-0.31) rectangle (0.24,0.04);
    \fill[#1] (0,-0.1) circle (0.05);
    \fill[#1] (-0.022,-0.12) -- (0.022,-0.12) -- (0.032,-0.22) -- (-0.032,-0.22) -- cycle;
  \end{scope}}},
  pics/lock/.default=inkcol,
  pics/client/.style={code={\begin{scope}[icon]
    \filldraw[draw=#1, fill=#1!12, rounded corners=2pt] (-0.26,-0.1) rectangle (0.26,0.27);
    \draw[#1, line width=1pt] (-0.15,0.15) -- (-0.07,0.085) -- (-0.15,0.02) (-0.01,0.02) -- (0.11,0.02);
    \filldraw[draw=#1, fill=#1!35] (-0.35,-0.2) -- (0.35,-0.2) -- (0.29,-0.13) -- (-0.29,-0.13) -- cycle;
  \end{scope}}},
  pics/client/.default=inkcol,
  pics/bars/.style={code={\begin{scope}[icon]
    \foreach \h [count=\i] in {0.12,0.34,0.17,0.46,0.09,0.25,0.07} {
      \fill[#1!70, rounded corners=0.5pt] ({-0.31+0.09*(\i-1)},-0.22) rectangle ++(0.062,\h);}
    \draw[#1] (-0.35,-0.22) -- (0.35,-0.22);
  \end{scope}}},
  pics/bars/.default=inkcol,
  pics/token1/.style={code={
    \fill[#1!35, rounded corners=2pt] (-0.16,-0.17) rectangle (0.16,0.11);
    \draw[keycap=#1] (-0.16,-0.13) rectangle (0.16,0.15);
    \node[text=#1, font=\sffamily\tiny, inner sep=0pt, transform shape] at (0,0.01) {$s_0$};
  }},
  pics/token1/.default=inkcol,
  pics/tokens/.style={code={
    \foreach \x/\t in {-0.175/0, 0.175/1} {
      \fill[#1!35, rounded corners=2pt] (\x-0.155,-0.17) rectangle (\x+0.155,0.11);
      \draw[keycap=#1] (\x-0.155,-0.13) rectangle (\x+0.155,0.15);
      \node[text=#1, font=\sffamily\tiny, inner sep=0pt, transform shape] at (\x,0.01) {$s_\t$};}
  }},
  pics/tokens/.default=inkcol,
  pics/lasttoken/.style={code={
    \draw[#1, line width=0.75pt, rounded corners=2pt, dash pattern=on 1.4pt off 1.2pt] (-0.33,-0.13) rectangle (-0.02,0.15);
    \fill[#1!35, rounded corners=2pt] (0.02,-0.17) rectangle (0.33,0.11);
    \draw[keycap=#1] (0.02,-0.13) rectangle (0.33,0.15);
    \node[text=#1, font=\sffamily\tiny, inner sep=0pt, transform shape] at (0.175,0.01) {$s_1$};
  }},
  pics/lasttoken/.default=inkcol,
  pics/attn/.style={code={
    \foreach \r/\row in {0/{2,4,1,3}, 1/{4,0,3,2}, 2/{1,3,4,0}} {
      \foreach \v [count=\c] in \row {
        \fill[vir\v, rounded corners=0.8pt] ({-0.31+0.158*(\c-1)},{0.075-0.15*\r}) rectangle ++(0.14,0.13);}}
  }},
  pics/attn/.default=inkcol,
  pics/sigmoid/.style={code={\begin{scope}[icon]
    \draw[inkcol, line width=0.5pt] (-0.33,-0.24) -- (0.33,-0.24);
    \draw[#1, line width=1.2pt] plot[domain=-0.33:0.33, samples=40] (\x, {-0.22+0.43/(1+exp(-17*\x))});
    \filldraw[draw=white, fill=#1, line width=0.6pt] (0.07,{-0.22+0.43/(1+exp(-17*0.07))}) circle (0.058);
  \end{scope}}},
  pics/sigmoid/.default=inkcol,
  pics/lowrank/.style={code={\begin{scope}[icon]
    \foreach \a [count=\i] in {0.9,0.4,0.65} {
      \pgfmathtruncatemacro\ta{70*\a}
      \fill[#1!\ta] (-0.33,{0.15-0.16*\i}) rectangle ++(0.1,0.16);
      \foreach \b [count=\j] in {0.5,1,0.7} {
        \pgfmathtruncatemacro\tm{70*\a*\b}
        \fill[#1!\tm] ({-0.17+0.16*(\j-1)},{0.15-0.16*\i}) rectangle ++(0.16,0.16);}}
    \foreach \b [count=\j] in {0.5,1,0.7} {
      \pgfmathtruncatemacro\tb{70*\b}
      \fill[#1!\tb] ({-0.17+0.16*(\j-1)},0.23) rectangle ++(0.16,0.1);}
    \draw[white, line width=0.5pt] (-0.33,-0.01) -- (0.31,-0.01) (-0.33,-0.17) -- (0.31,-0.17)
                                   (-0.01,-0.33) -- (-0.01,0.33) (0.15,-0.33) -- (0.15,0.33);
    \draw[#1] (-0.33,-0.33) rectangle (-0.23,0.15) (-0.17,0.23) rectangle (0.31,0.33) (-0.17,-0.33) rectangle (0.31,0.15);
  \end{scope}}},
  pics/lowrank/.default=inkcol,
  pics/layers/.style={code={\begin{scope}[icon]
    \foreach \y/\t in {-0.15/14, 0/28, 0.15/45} {
      \filldraw[draw=#1, fill=#1!\t] (-0.32,\y) -- (0,\y+0.115) -- (0.32,\y) -- (0,\y-0.115) -- cycle;}
  \end{scope}}},
  pics/layers/.default=inkcol,
  pics/directions/.style={code={\begin{scope}[icon]
    \filldraw[draw=#1!60, fill=#1!10, line width=0.6pt] (-0.34,-0.24) -- (0.16,-0.24) -- (0.34,0.2) -- (-0.16,0.2) -- cycle;
    \draw[#1, line width=0.9pt, -{Stealth[length=3.2pt, width=3pt]}] (-0.19,-0.14) -- (0.21,-0.06);
    \draw[#1, line width=0.9pt, -{Stealth[length=3.2pt, width=3pt]}] (-0.19,-0.14) -- (-0.01,0.12);
    \fill[#1] (-0.19,-0.14) circle (0.04);
  \end{scope}}},
  pics/directions/.default=inkcol,
  pics/check/.style={code={
    \draw[#1, line width=1.7pt, line cap=round, line join=round] (-0.2,0) -- (-0.06,-0.15) -- (0.22,0.18);
  }},
  pics/check/.default=okcol,
  pics/cross/.style={code={
    \draw[#1, line width=1.7pt, line cap=round] (-0.15,-0.15) -- (0.15,0.15) (-0.15,0.15) -- (0.15,-0.15);
  }},
  pics/cross/.default=nocol,
}
\pgfplotsset{
  paperaxis/.style={
    scale only axis, axis x line*=bottom, axis y line*=left, axis line style={line width=0.6pt, draw=black},
    tick style={line width=0.5pt, color=black}, major tick length=2.5pt, minor tick length=1.5pt,
    tick label style={font=\sffamily\footnotesize, /pgf/number format/1000 sep={}}, label style={font=\sffamily\small},
    xticklabel={$\mathsf{\pgfmathprintnumber{\tick}}$}, yticklabel={$\mathsf{\pgfmathprintnumber{\tick}}$},
    title style={font=\sffamily\footnotesize, yshift=-2pt}, legend style={font=\sffamily\footnotesize, draw=none,
    fill=none, inner sep=1pt, row sep=-1pt}, legend cell align=left, every axis plot/.append style={line width=0.9pt},
  },
  paperlogy/.style={log basis y=10, yticklabel={$\mathsf{10}^{\mathsf{\pgfmathprintnumber{\tick}}}$}},
  paperlogx/.style={log basis x=10, xticklabel={$\mathsf{10}^{\mathsf{\pgfmathprintnumber{\tick}}}$}},
}
\newcommand{\granted}{\tikz[baseline=-0.6ex]{\fill[inkcol] (0,0) circle (2.4pt);}}
\newcommand{\notgranted}{\tikz[baseline=-0.6ex]{\draw[inkcol, line width=0.7pt] (0,0) circle (2.2pt);}}

\newcommand{\twoline}[2]{\begin{tabular}[b]{@{}c@{}}#1\\#2\end{tabular}}
\newcommand{\tabicon}[2]{\makebox[0.58cm][c]{\tikz[baseline=-0.6ex]{\pic[scale=0.75]{#1=#2};}}}
\newcommand{\yesmark}{\tikz[baseline=-0.6ex]{\pic[scale=0.55]{check};}}
\newcommand{\tabgroup}[2]{\addlinespace[2pt]\multicolumn{#1}{@{}l}{\textcolor{inkcol}{\textit{#2}}}}
\newcommand{\nomark}{\tikz[baseline=-0.6ex]{\pic[scale=0.55]{cross};}}


\newcommand{\DQ}{\Delta_{Q}}
\newcommand{\DV}{\Delta_{V}}
\newcommand{\DQl}[1]{\Delta_{Q}^{(#1)}}
\newcommand{\DVl}[1]{\Delta_{V}^{(#1)}}
\newcommand{\hDQ}{\hat{\Delta}_{Q}}
\newcommand{\hDV}{\hat{\Delta}_{V}}
\newcommand{\err}{\varepsilon}
\newcommand{\fid}{\rho}

\newcommand{\vocab}{\mathcal{V}}
\newcommand{\probe}{\vu}
\newtheorem{proposition}{Proposition}

\title{Recovering LoRA Adapter Weights from Log-Probabilities}

\author{\name Xujun Che, Xi Niu, Haopeng Zhang, Depeng Xu \\
      \addr University of North Carolina at Charlotte \\
      {\normalfont\small\texttt{\{xche, xniu2, hzhang55, dxu7\}@charlotte.edu}}}

\def\month{MM}
\def\year{YYYY}
\def\openreview{\url{https://openreview.net/forum?id=XXXX}}

\begin{document}

\maketitle

\begin{abstract}
Fine-tuning a public base model with a low-rank adapter is the standard way to build a deployed language model, and the adapter is then the only proprietary part of the deployment. We show that it can be recovered at the parameter level, not merely imitated, from the next-token log-probabilities a standard inference interface returns, using nothing but prompts of ordinary tokens and the public base. The attack rests on prompts so short that each attention head has a single free weight, which turns every response into linear equations in the adapter. On GPT-2 small with rank-one adapters trained on text, five thousand prompts recover every layer's query and value increments to a relative error of $10^{-8}$, and the clones are indistinguishable from their victims to double-precision rounding. The same procedure recovers rank-four and rank-eight adapters and carries over to Llama-3.2-1B. The number of prompts needed is bounded below by the model dimension, and the bound is tight. Returning only the $20$ or $5$ largest log-probabilities does not prevent recovery once longer prompts are used. What binds is the victim's arithmetic: under bf16 the recovered parameters stay $10$--$20\%$ from the truth, yet the clone behaves within ten percent of the victim's own redeployment noise, on a real serving stack as in simulation. The protection an interface offers is set by its precision, truncation and noise, not by the size of the increment.
\end{abstract}

\section{Introduction}
\label{sec:intro}
A deployed language model is rarely trained from scratch. The common recipe adapts a public base model with a low-rank increment: LoRA freezes the pretrained weights $W_0$ and adds $\Delta=AB$ of rank $r\ll d$ to selected projections \citep{hu2022lora}, and serving systems hold one copy of the base and switch thousands of adapters on top of it \citep{sheng2024slora}. The base is public, so the increment is the only proprietary part of the deployment: it carries the private data, domain knowledge and alignment choices that separate the product from a model anyone can download.

We ask whether the increment stays secret behind a standard inference interface. The attacker knows the base model, submits prompts of legal tokens, and reads next-token log-probabilities. Its goal is \emph{parameter-level} recovery: an estimate $\hat\Delta$ numerically close to $\Delta$ itself, not a behavioural imitation obtained by distillation \citep{jagielski2020high,wang2025stolenlora}. A distilled surrogate reproduces the victim only where it was queried \citep{stanton2021does}. Recovered weights are the deployed model: they match it on every input and give white-box access to everything that follows, from gradient-based membership inference and data extraction \citep{nasr2019comprehensive,carlini2021extracting} to the removal of safety alignment \citep{qi2024finetuning,arditi2024refusal} and the forging of provenance fingerprints \citep{zeng2024huref,nikolic2025model}.

Recovering attention parameters from queries has been studied in theory \citep{bhattamishra2026provably,kim2026multihead} and in the cryptanalytic tradition that treats a network's weights as a key \citep{carlini2020cryptanalytic,wang2026cryptanalytic,xu2026finiteprecision}. Those results assume an oracle that accepts arbitrary real-valued inputs, returns raw pre-softmax scalars and computes in near-exact arithmetic, and they draw the secrets at random, as Table~\ref{tab:oracle} summarises. A production interface offers none of this: prompts are discrete tokens, the output is a probability vector, the victim computes in reduced precision, and the secret was produced by training. We add one assumption, that the base model is known. It is the defining premise of the LoRA setting, and an attack that succeeds under this weaker oracle also succeeds under the stronger ones.

\begin{figure}[t]
\begin{center}
\includegraphics{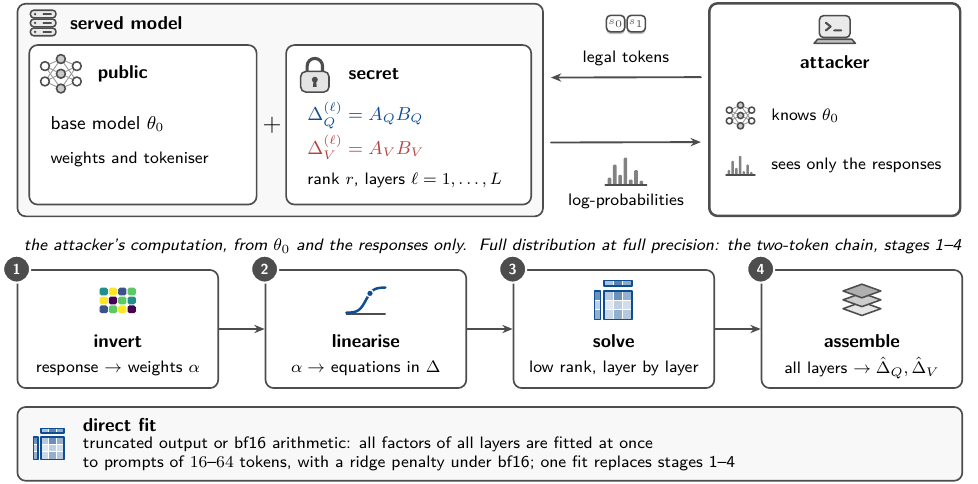}
\end{center}
\caption{Setting and attack. Top: a public base plus a secret low-rank increment in every layer, behind an interface that returns next-token log-probabilities. Bottom: the two routes of the attack, chosen by the interface. The two-token chain applies when the whole distribution is returned at full precision. Otherwise one direct fit of all factors replaces its four stages.}
\label{fig:overview}
\end{figure}

Figure~\ref{fig:overview} sketches the attack. It is one least-squares problem, to find the increment whose responses match the victim's, and the interface decides how that problem can be solved. When the server returns the whole distribution at full precision, a prompt of two tokens leaves each attention head a single free weight. The attacker recovers these $LH$ weights from the response with its own copy of the base, and each weight fixes a score difference that is linear in the query increment, so every prompt yields one bilinear measurement per head and the measurements of a layer determine its increment by low-rank least squares. This two-token chain is exact and needs five thousand prompts. When the output is truncated or the arithmetic is bf16, a response no longer determines the per-prompt weights, and the attacker fits all factors directly to longer prompts, with a ridge penalty under bf16, at a higher query cost.

Our contributions are the following.
\begin{itemize}
\item \textbf{End-to-end recovery of whole adapters.} On GPT-2 small, the query and value increments of all twelve layers are recovered from prompts of at most two tokens: to a relative error of $10^{-8}$ on ten rank-one adapters trained on text, $10^{-7}$ at ranks four and eight, and $4\times10^{-6}$ for Llama-3.2-1B, with every clone indistinguishable from its victim up to double-precision rounding.
\item \textbf{A query lower bound with a mechanism.} Each prompt contributes one probe direction per layer, shared by all heads, so the input-side factor of $\DQ$ is identifiable only once the probes span $\mathbb{R}^{d}$: $m\ge d$ prompts, whatever the rank and the number of heads. The bound is tight: recovery fails at $m=d$ and succeeds at $m=d+16$.
\item \textbf{Truncated outputs.} Returning only the $k$ largest log-probabilities defeats the two-token chain. Prompts of $16$ tokens expose the input-side factor through many keys at once, and a direct fit to such responses recovers whole adapters to the floor from top-$20$ and top-$5$ outputs.
\item \textbf{Where arithmetic precision binds.} bf16 arithmetic adds rounding noise of $2$--$4\%$ to every response, coherent with the weak directions of the measurement operator, so the recovered increment stays $0.1$--$0.2$ from the truth. The clone's behaviour is nevertheless within $6$--$10\%$ of the victim's own redeployment noise, on a vLLM server as in simulation. With truncation as well, recovery needs the log-probabilities of the prompt positions, and on Llama-3.2-1B the clones are then at $1.3$ to $1.8\times$ the redeployment noise over three adapters, $1.3\times$ at the best strength.
\end{itemize}

\begin{table}[t]
\caption{What each attack relies on. Filled: relied on; open: not; dash: no experiments reported. Prior work: \citet{bhattamishra2026provably}, \citet{kim2026multihead}, \citet{wang2026cryptanalytic} and \citet{xu2026finiteprecision}.}
\label{tab:oracle}
\begin{center}
\small
\setlength{\tabcolsep}{6pt}
\renewcommand{\arraystretch}{1.15}
\begin{tabular}{lcccc@{\hspace{18pt}}c}
\toprule
 & \multicolumn{4}{c}{Prior work} & \\
\cmidrule(lr){2-5}
The attack relies on\ldots & \twoline{Bhattamishra}{et al.} & \twoline{Kim \&}{Kim} & \twoline{Wang}{et al.} & \twoline{Xu}{et al.} & \twoline{\textbf{This}}{\textbf{work}} \\
\midrule
real-valued inputs of its choice   & \granted & \granted & \granted & \granted & \notgranted \\
raw scalar outputs                 & \granted & \granted & \granted & \granted & \notgranted \\
exact arithmetic                   & \granted & \granted & \notgranted & \notgranted & \notgranted \\
randomly constructed secrets       & -- & \granted & \granted & \notgranted & \notgranted \\
evaluation on a toy model          & -- & \granted & \granted & \granted & \notgranted \\
\midrule
knowledge of the base model        & \notgranted & \notgranted & \notgranted & \notgranted & \granted \\
\bottomrule
\end{tabular}
\end{center}
\end{table}

\section{Related work}
\label{sec:related}
\paragraph{Parameter extraction from queries.} \citet{tramer2016stealing} recovered simple models by treating each API response as an equation in the parameters, and \citet{carlini2020cryptanalytic} cast the extraction of ReLU networks as cryptanalysis, since made polynomial-time and extended to hard labels, other activations and architectures \citep{canales2024polynomial,chen2024hardlabel,carlini2025hardlabel,asselineau2026nonlinear,qi2026various,sun2026cnn,wei2026rnn,liu2026navigating,xu2026finiteprecision}. For attention, \citet{bhattamishra2026provably} learn a softmax head exactly from queries, and \citet{kim2026multihead} and \citet{wang2026cryptanalytic} give algorithms for multi-head layers validated on a layer of width $8$. Appendix~\ref{app:relatedtable} tabulates the interfaces and the evidence of these attacks.

\paragraph{Extraction from language-model interfaces.} Functional extraction trains an imitation from the victim's outputs \citep{orekondy2019knockoff,krishna2020thieves}, and for LoRA, StolenLoRA distils an adapter with similar behaviour without recovering its parameters \citep{wang2025stolenlora}. \citet{zanella2021greybox} assume a known pretrained model and recover the final layer of a fine-tuned classifier, and \citet{carlini2024stealing} and \citet{finlayson2024logits} recover the final projection or the hidden dimension of production language models. Our target is the increment inside the attention layers of every block.

\paragraph{Low-rank increments.} Trained LoRA updates are low-rank and structured in ways that differ from full fine-tuning \citep{biderman2024lora,shuttleworth2024lora}. Work on increments from weights is white-box \citep{horwitz2024recovering,vasani2025phlora,goel2025learning}. Each of our measurements is the inner product of the unknown increment with a known rank-one matrix, a sensing model with established low-rank recovery guarantees \citep{kueng2017low,kabanava2016stable,rauhut2017lowrank}.

\section{Setting and threat model}
\label{sec:setting}

\subsection{Model and increment}
The victim is a decoder-only Transformer with $L$ layers, $H$ attention heads of width $h$ per layer, model dimension $d=Hh$, and vocabulary $\vocab$. In layer $\ell$ the query and value projections are $W_Q^{(\ell)},W_V^{(\ell)}\in\mathbb{R}^{d\times d}$, and head $j$ reads the columns $(j-1)h+1,\dots,jh$. The fine-tune adds a rank-$r$ increment to each of them,
\begin{equation}
W_Q^{(\ell)}\;\to\;W_Q^{(\ell)}+\DQl{\ell},\qquad \DQl{\ell}=A_Q^{(\ell)}B_Q^{(\ell)},\qquad A_Q^{(\ell)}\in\mathbb{R}^{d\times r},\ B_Q^{(\ell)}\in\mathbb{R}^{r\times d},
\label{eq:lora}
\end{equation}
and likewise for $V$. The factorisation is defined only up to $A\to AG$, $B\to G^{-1}B$ for invertible $G$, so only the product is identifiable, and all errors below are measured on products. The input-side factor $A^{(\ell)}$ multiplies the layer input, which is common to all heads, while the output-side factor splits into per-head slices $B_j^{(\ell)}\in\mathbb{R}^{r\times h}$, and a layer has $r(2d-r)$ free parameters. We write $\theta_0$ for the base and $\theta_0+\Delta$ for the victim, where $\Delta$ collects all $2L$ increments.

\subsection{Threat model}
\label{sec:threat}
The attacker's goal is to return $\hat\Delta$ that minimises $\lVert\hat\Delta-\Delta\rVert$, not a model that reproduces the victim's outputs while differing in its weights.
\begin{itemize}
\item \textbf{Knowledge.} The architecture, the tokeniser and the base weights $\theta_0$, which it may run locally at any precision, and the projections the adapter modifies and its rank $r$. It does not know $\Delta$ or the text the adapter was trained on.
\item \textbf{Queries.} Prompts of legal tokens, answered with next-token log-probabilities at the last position, the read-out position. The attacker chooses the prompt length: one or two tokens when the interface returns the whole distribution at full precision, and $16$ to $64$ tokens otherwise.
\item \textbf{Restrictions.} It cannot feed real-valued vectors to any layer, read internal activations or scores, or assume the victim computes exactly.
\end{itemize}
A provider controls four variables of this interface: the arithmetic precision of the forward pass; truncation of the output to the $k$ largest log-probabilities with logit bias disabled; whether the log-probabilities of the prompt positions are returned as well, as the \texttt{echo} and \texttt{prompt\_logprobs} options of common servers do; and post-processing of the returned values. The experiments vary each of them. They bind the victim only, so reduced precision limits the attack solely through the noise it adds to the responses.

\subsection{Metrics}
\label{sec:metrics}
The \emph{parameter error} is the relative Frobenius error of the recovered product,
\begin{equation}
\err=\frac{\lVert\hat\Delta-\Delta\rVert_F}{\lVert\Delta\rVert_F},
\end{equation}
computed over all layers at once, the \emph{whole-block error}, for $\DQ$, for $\DV$ and for both together ($\err_Q$, $\err_V$, $\err$). The \emph{behavioural fidelity} compares the clone with the victim on held-out text through next-token distributions, normalised by the effect of the fine-tune,
\begin{equation}
\fid=\frac{\mathrm{KL}\!\left(p_{\theta_0+\Delta}\,\Vert\,p_{\theta_0+\hat\Delta}\right)}{\mathrm{KL}\!\left(p_{\theta_0+\Delta}\,\Vert\,p_{\theta_0}\right)},
\label{eq:rho}
\end{equation}
so that $\fid=1$ means the clone is no closer to the victim than the base is. Normalising by the effect of the fine-tune makes the fidelity comparable across adapters and models. The \emph{query cost} is the total number of prompts sent to the victim, including those used to select and validate intermediate solutions. A victim that computes at reduced precision does not reproduce its own outputs exactly. The same increment deployed a second time, with the rounding decorrelated by a different batch composition, has a fidelity $\fid_{\mathrm{redeploy}}>0$ against the first deployment, and the same increment computed in fp64 has $\fid_{\mathrm{impl}}$. For such victims we report $\fid/\fid_{\mathrm{redeploy}}$, the distance of the clone from the victim in units of the victim's own deployment noise. A ratio of one means the clone is as close to the victim as a second copy of the victim is. Appendix~\ref{app:derivations} relates the two measures: for small errors the fidelity grows as the square of the parameter error.

\section{Method}
\label{sec:method}
\subsection{One objective, two routes}
\label{sec:routes}
The attacker runs its own copy of the base in fp64 and can compute, for any candidate increment $\theta=\{A_Q^{(\ell)},B_Q^{(\ell)},A_V^{(\ell)},B_V^{(\ell)}\}_{\ell\le L}$ and any prompt $i$, the visible part $y_i(\theta)$ of the response its model would give. The attack is the nonlinear least-squares problem
\begin{equation}
\min_{\theta}\ \sum_{i}\bigl\lVert y_i^{\mathrm{victim}}-y_i(\theta)\bigr\rVert^{2},
\label{eq:objective}
\end{equation}
where the visible part is the vector of log-probabilities over the coordinates the interface returns, centred by subtracting its mean. Centring is needed because a log-probability is defined only up to the softmax normaliser, which the attacker cannot reproduce when the interface hides part of the distribution, and a logit bias or numerical offset likewise shifts every coordinate alike. Such a per-prompt constant carries no information about the increment, and subtracting the mean removes it, so both routes fit differences between log-probabilities and nothing else.

Besides the factors, every prompt brings unknowns of its own: the $LH$ attention weights at its read-out position, which the increment sets but the attacker does not observe. Whether these per-prompt unknowns can be solved from the prompt's own response is what divides the problem into two cases.

When the interface returns the whole distribution at full precision, a two-token response determines them. It has far more coordinates than the $LH$ unknowns, so the attacker can invert it to numerical precision and read success off the residual. The increment is then read off the recovered weights, one bilinear equation per head and prompt, and the problem separates into one small low-rank problem per layer. This is the two-token chain. It needs the fewest prompts, five thousand for a whole adapter, it is exact to the rounding level of the arithmetic, and its structure is what yields the query lower bound below and the attacker-visible checks that let it run unattended.

When the output is truncated to $k$ log-probabilities, a response has fewer coordinates than it has attention weights and no inversion is possible. When the victim computes in bf16, the inversion is possible in principle, but every response carries noise of a few percent and the residual no longer separates a correct inversion from a wrong one. In both cases the per-prompt unknowns must be fitted together with the factors. This is the direct fit: a single least-squares problem over all factors of all layers, in which the constraints grow with the number and the length of the prompts while the unknowns do not. It needs prompts long enough to expose the factors through many keys at once, two to eight times as many of them, and a computation that grows with the square of the parameter count. Under noise it is regularised, as described below. The direct fit reaches the floor even from top-$5$ outputs, so the two routes are two ways of solving one problem, and the interface decides which is open.

\subsection{The two-token chain}
\label{sec:twotoken}
\paragraph{The attention weight is a sufficient statistic.}\label{sec:sufficient}
The query projection influences the output only through attention scores, and the scores only through the softmax weights $\alpha$, so two parameter settings that induce the same attention weights at every layer, head and position produce identical outputs. Appendix~\ref{app:derivations} gives the derivation. In a two-token prompt the read-out position attends over two positions, so the softmax of head $j$ in layer $\ell$ is a logistic function of a single score difference, and the head has a single free weight $\alpha^{(\ell)}_j$, the observation from which \citet{bhattamishra2026provably} learn a single softmax head from real-valued queries. Everything downstream of these weights, the value mixing, the output projections and all later layers, is the public base. The response is therefore a known function of $LH$ scalars, and recovering them is the only nonlinear step. Everything that leads from these scalars to the increment is bilinear least squares.

\paragraph{From responses to attention weights.}\label{sec:inversion}
For each prompt the attacker finds the attention weights at which its copy of the base reproduces the victim's response, by nonlinear least squares over the $LH$ coordinates, independently per prompt. The solve starts from the base model's own attention weights, which the attacker can compute, and takes Levenberg--Marquardt steps with the exact Jacobian. The comparison uses the centred values of \eqref{eq:objective}, with the common-mode component removed from residual and Jacobian, which amounts to fitting a per-prompt intercept. The final residual is an attacker-visible quality score for the prompt: a residual far above the numerical floor flags a wrong inversion without any knowledge of the truth. Appendix~\ref{app:solver} describes the solver and its error bars.

\paragraph{Bilinear measurements.}\label{sec:measurements}
Each recovered weight is now turned into an equation in the increment. The pre-softmax score difference between the two key positions is linear in the query projection. Subtracting the contribution of the public weights from the score difference implied by the recovered weight, and multiplying by $\sqrt{h}$, leaves one scalar per head that is bilinear in the increment,
\begin{equation}
b_{i,j} \;=\; \probe_i^{\top}\,\DQl{\ell}\,\vk_{i,j},
\label{eq:bilinear}
\end{equation}
where $\probe_i\in\mathbb{R}^{d}$ is the input to layer $\ell$ at the read-out position of prompt $i$, the \emph{left probe}, and $\vk_{i,j}$ is the difference of the two key vectors of head $j$ embedded on the coordinates of that head, the \emph{right probe}. Both are computed by running the base on the prompt with the recovered attention weights, so the attacker knows them. On the value side, once the output-side directions $B_V^{(\ell)}$ are fixed, each prompt gives linear equations in $A_V^{(\ell)}$.

\paragraph{Low-rank recovery on the quotient space.}\label{sec:lowrank}
Collecting the measurements of a layer gives
\begin{equation}
\hat\Delta^{(\ell)}_Q \in \argmin_{\operatorname{rank}\Delta\le r}\ \sum_{i,j}\bigl(\probe_i^{\top}\Delta\,\vk_{i,j}-b_{i,j}\bigr)^{2},
\label{eq:lowrank}
\end{equation}
solved jointly over the heads of the layer, since they share the input-side factor, and on the quotient by the gauge $A\to AG$, $B\to G^{-1}B$. Joint solving is what makes the problem well posed: a single head sees only its own $h$ output coordinates of the increment, whereas the $H$ heads together constrain the shared input-side factor. A layer of rank $r$ has $r(2d-r)$ free parameters and $mH$ measurements, and the ratio of the two, which grows with the prompt count $m$ and shrinks with the rank, is kept at two or more. A spectral initialisation followed by alternating least squares solves most layers. When the attacker-visible fit residual stays above a threshold, the layer is re-solved with a block solver that works on the product directly and does not depend on the initialisation.

\paragraph{Selecting reliable measurements.}\label{sec:selection}
On a minority of prompts the inversion stops in a poor basin, which corrupts that prompt's measurements. Before solving~\eqref{eq:lowrank} we discard $(\text{prompt},\text{head})$ pairs whose predicted measurement error, computed from the inversion residual and its local sensitivity, exceeds a fixed threshold.

\paragraph{Recovering a whole adapter.}\label{sec:chain}
The output-side value directions $B_V^{(\ell)}$ enter every response through the values that the attention mixes, so the per-prompt inversion above needs them first. They are estimated for all layers at once. A global least-squares fit to the pooled single- and two-token responses gives an initial estimate. A variable-projection refinement on a small set of two-token prompts then optimises the directions alone, re-solving the per-prompt attention weights and value coefficients at every trial point. If the refinement stalls above the numerical floor set by the victim's arithmetic, the attacker re-seeds one layer at a time along the leading singular direction of the residual's sensitivity and continues from the candidate with the lowest residual. If the stall persists, the attacker draws fresh pools and repeats. When several pools have stalled, the one layer on which their solutions disagree is re-seeded alone, along several directions. The directions are accepted when the held-out residual reaches the floor. With them fixed, each layer is recovered by the steps above, after checking that the matrix of left probes $U_\ell=[\probe_1,\dots,\probe_m]$ has rank $d$. A deficient rank is reported rather than solved around, for the reason given below. Algorithm~\ref{alg:chain} summarises the procedure. Every decision in it, the acceptance tests, the re-seeding trigger and the solver escalation, is computed from residuals and ranks, so the chain runs unattended and never needs the truth to know whether a step has succeeded.

\subsection{How many prompts the chain needs}
\label{sec:identifiability}
A two-token prompt yields $H$ measurements per layer, so counting measurements against parameters suggests that a rank-one layer, with $2d-1$ free parameters, needs only about $2d/H$ prompts. The binding constraint is instead the number of distinct left probes.

\begin{proposition}
\label{prop:span}
Let $U_\ell\in\mathbb{R}^{d\times m}$ collect the left probes of layer $\ell$ over $m$ prompts and let $P_\ell$ be the orthogonal projector onto their span. The measurements of all heads depend on $\DQl{\ell}$ only through $P_\ell\DQl{\ell}$. Consequently $\DQl{\ell}$ is identifiable only if $\operatorname{rank}(U_\ell)=d$, which requires $m\ge d$ prompts, for every rank $r$ and every number of heads $H$.
\end{proposition}
If $P_\ell N=0$ then $\probe_i^{\top}N=0$ for every $i$, so $\DQl{\ell}$ and $\DQl{\ell}+N$ produce the same measurements for every right probe, and $N=(I-P_\ell)G\,B_Q^{(\ell)}$ keeps the rank at most $r$. More heads multiply the measurements per prompt but not the number of left probes, because all heads of a layer read the same input. The rank of $U_\ell$ is computable by the attacker, so non-identifiability is detectable before any solve. In the first layer the left probe depends on the last token only, so repeated last tokens lose rank, and sampling them without replacement places the bound exactly at $m=d$.

Two consequences follow: the prompt budget does not grow with the rank or the number of heads, and the bound is checkable before any solve, from the rank of a matrix the attacker can compute. The bound concerns the chain, where each prompt contributes one probe per layer. The direct fit is discussed next.

\paragraph{Query accounting.}\label{sec:accounting}
One whole adapter recovered by Algorithm~\ref{alg:chain} costs $5000$ prompts, sent up front as a single-token and a two-token pool of $2500$ each and reused by every later stage. Table~\ref{tab:queries} in Appendix~\ref{app:queries} itemises the ledger. The per-layer recovery uses the first $m$ prompts of the two-token pool, and Proposition~\ref{prop:span} requires $m\ge d$ of them. The cost of the attack is the total. The direct fit sends a single pool of longer prompts, whose size is stated with each experiment.

\subsection{The direct fit}
\label{sec:joint}
\paragraph{Information per prompt.}
Fitting the factors directly raises a question the chain never faces: which prompts make the factors identifiable from the responses alone? The two-token design exposes the input-side factor of a head through a single number per prompt, the product of $\probe_i^{\top}A_Q^{(\ell)}$ with one key difference, which suffices for the chain but leaves the direct fit without a usable landscape. A prompt of $T$ tokens removes the weakness. Its read-out position attends over $T$ keys, so the increment shifts $T-1$ score differences per head, in proportion to the projections of $\probe_i^{\top}A_Q^{(\ell)}$ on $T-1$ known key directions, and the pattern across keys encodes the direction of the input-side factor directly. Every position of the prompt is moved by the same increment, so the constraints grow with $T$ while the unknowns do not. With such prompts the increment is recovered by a direct fit of~\eqref{eq:objective} over all $L(3d+d_v)$ factor parameters at once, by Levenberg--Marquardt with the exact Jacobian from random initial factors, accepted when the held-out residual reaches the floor. The prompt length decides whether the direct fit converges, which the experiments test by changing nothing but $T$.

\paragraph{Victims whose responses are noisy.}\label{sec:ridge}
When the victim computes at reduced precision, each response carries rounding noise and~\eqref{eq:objective} becomes a nonlinear regression with a noisy right-hand side, whose least-squares solution is biased along the weak directions of the measurement operator. A ridge penalty controls the bias: the attacker minimises $\sum_i\lVert y_i^{\mathrm{victim}}-y_i(\theta)\rVert^{2}+\lambda\lVert\theta\rVert^{2}$ for a grid of strengths $\lambda$, expressed as fractions of the largest eigenvalue of the Gauss--Newton matrix, and selects $\lambda$ by the residual on held-out prompts. Appendix~\ref{app:ridge} gives the grid and the selection rule. Least squares is the member $\lambda=0$ of the family. No counterpart of Proposition~\ref{prop:span} applies to the direct fit: every position of a $T$-token prompt contributes a probe, so the span is reached with far fewer prompts, and the budget is set by the conditioning of the fit and, under noise, by the noise level, which the experiments measure.

\begin{algorithm}[t]
\caption{The two-token chain: end-to-end recovery of $\{\DQl{\ell},\DVl{\ell}\}_{\ell=1}^{L}$}
\label{alg:chain}
\begin{algsteps}[1]
\REQUIRE public base $\theta_0$, interface $\mathcal{O}$, rank $r$
\STATE Query $\mathcal{O}$ on a pool of single-token and a pool of two-token prompts, and split each into fit and held-out sets.
\STATE Estimate the value directions $\{B_V^{(\ell)}\}$ by a global fit followed by variable projection on two-token prompts, re-seeding one layer at a time if the residual stalls and drawing fresh pools if the stall persists. Accept them when the held-out residual reaches the floor.
\FOR{$\ell=1,\dots,L$}
\STATE For each two-token prompt, recover the attention weights and form $b_{i,j}$, $\probe_i$, $\vk_{i,j}$.
\STATE Discard pairs with large predicted error.
\STATE \textbf{if} $\operatorname{rank}(U_\ell)<d$ \textbf{then} report layer $\ell$ as not identifiable.
\STATE Solve~\eqref{eq:lowrank} for $\hDQ^{(\ell)}$, escalating the solver if the fit residual exceeds the threshold.
\STATE Solve the linear system for $\hat A_V^{(\ell)}$ and set $\hDV^{(\ell)}=\hat A_V^{(\ell)}\hat B_V^{(\ell)}$.
\ENDFOR
\ENSURE $\hDQ^{(\ell)},\hDV^{(\ell)}$ for all $\ell$
\end{algsteps}
\end{algorithm}

\begin{figure}[t]
\begin{center}
\includegraphics{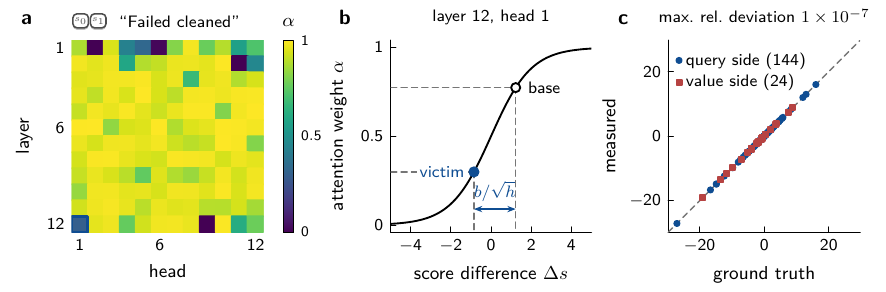}
\end{center}
\caption{One response yields linear equations (a trained GPT-2 adapter). (a) Attention weights of all heads, recovered from the response. (b) Each weight fixes a score difference $\Delta s$ through a sigmoid. In the framed head, the shift from base (open) to victim (filled) is the measurement $b$ of \eqref{eq:bilinear}. (c) All measurements of this response against ground truth.}
\label{fig:mechanism}
\end{figure}

\section{Experiments}
\label{sec:experiments}
The first part tests the chain, from its query bound to whole adapters across ranks, models and precisions, and the second tests the direct fit on the interfaces that force it, truncated outputs and bf16 arithmetic.

\subsection{Protocol}
\label{sec:protocol}
Our main model is GPT-2 small ($L=12$, $H=12$, $h=64$, $d=768$, $\lvert\vocab\rvert=50257$). The second is Llama-3.2-1B ($L=16$, $d=2048$, $32$ query heads sharing $8$ key--value heads, $\lvert\vocab\rvert=128256$), with grouped-query attention, rotary positions and RMS normalisation. The adapters are LoRA increments on the query and value projections of every layer, trained jointly under one language-modelling loss on WikiText-2 for $300$ steps, without early stopping or rescaling. For GPT-2 small the validation loss falls from $4.01$ to $3.70$--$3.83$ nats. The main configuration uses ten rank-one GPT-2 adapters, $\mathcal{A}_1$ to $\mathcal{A}_{10}$, trained from ten seeds, and the rank-four, rank-eight and Llama configurations use three adapters each. Appendix~\ref{app:details} gives the training and evaluation details. Two-token prompts are drawn from the legal tokens, $16$-token prompts are sampled from the public base, and $64$-token prompts are windows cut from web text or from WikiText paragraphs disjoint from training and evaluation, prefixed by the tokeniser's beginning-of-sequence token where stated. The victim runs in fp64, in fp32, in a mixed configuration with bf16 weights and fp32 arithmetic, or in bf16 throughout, the default of inference servers. The attacker always computes in fp64.

\paragraph{What counts as success.} The attack uses only the victim's responses and the public base. The true increment enters only the metrics $\err$ and $\fid$, the latter measured on $64$ WikiText-2 paragraphs disjoint from the training data. In fp64 a configuration counts as recovered when $\err_Q$, $\err_V$ and $\err$ are all at most $10^{-4}$. At reduced precision no estimator can undo the rounding of the responses, so we ask instead whether the attack reaches the floor the regime permits: the noise floor of the parameter error under fp32 and mixed precision, and under bf16 the ratio $\fid/\fid_{\mathrm{redeploy}}$.

\subsection{The two-token chain}
\label{sec:expchain}
\begin{figure}[t]
\begin{center}
\includegraphics{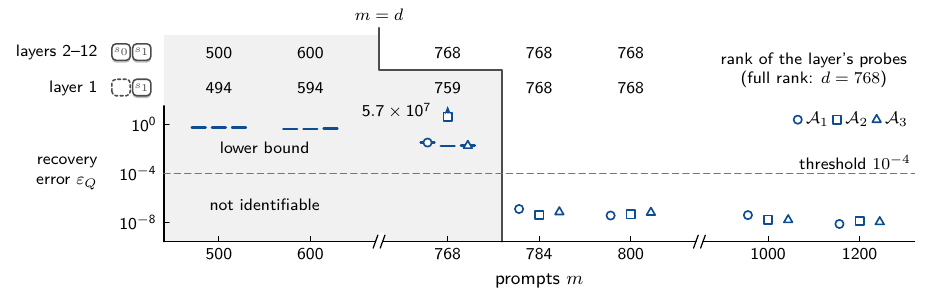}
\end{center}
\caption{The query lower bound in practice (three GPT-2 adapters). Top: rank of each layer's probes. Bottom: whole-block error $\err_Q$ (markers) and its lower bound, the norm of the part of $\DQ$ outside the probe span (dashes). Shaded: some layer has rank below $d$.}
\label{fig:querycost}
\end{figure}

\paragraph{The query bound in practice.}\label{sec:wall}
Figure~\ref{fig:querycost} tests Proposition~\ref{prop:span} on three GPT-2 adapters. Below $d$ every layer is rank deficient, and the part of $\DQl{\ell}$ outside the probe span, of relative norm $0.46$--$0.58$ at $m=500$, is a floor on the error of any solver. At $m=768=d$ layers $2$--$12$ have full rank, but the first layer has rank $759$, because its probe depends only on the last token and $768$ prompts contain $759$ distinct ones. Recovery fails on all three adapters, and on two of them the error equals the norm of the part of $\DQ$ outside the span. The smallest $m$ at which every layer has full rank is $777$ or $778$, and at $m=784$ the adapters $\mathcal{A}_1$ to $\mathcal{A}_5$ are recovered, with $\err_Q$ between $3.4\times10^{-8}$ and $3.0\times10^{-7}$. The fit residual does not reveal the failure at $m=768$, but the rank check of the chain does. Appendix~\ref{app:layers} tabulates the rank and conditioning of every layer's probe matrix, and shows that drawing the last tokens without replacement attains the bound at exactly $m=d$. The bound is thus a property of the interface, not of the solver: no solver recovers what lies outside the probes' span.

\begin{figure}[t]
\begin{center}
\includegraphics{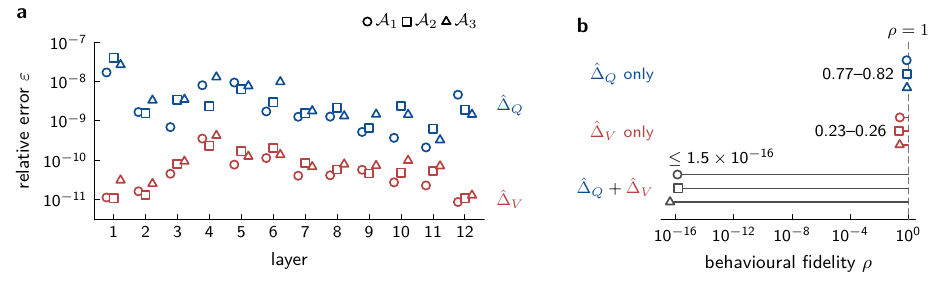}
\end{center}
\caption{Three whole adapters at $m=1200$. (a) Relative error of each layer's recovered increments. (b) Fidelity of clones carrying $\hDQ$ only, $\hDV$ only, or both. Stems start at $\fid=1$, the base model.}
\label{fig:layers}
\end{figure}

\paragraph{Whole adapters.}\label{sec:whole}
Table~\ref{tab:main} collects the whole-adapter results in three blocks, double precision, reduced precision and bf16. In double precision all ten GPT-2 adapters are recovered end to end. With $m=1200$ two-token prompts in the per-layer stage, the whole-block error is $0.5$--$3.0\times10^{-8}$ for $\DQ$ and $0.4$--$2.4\times10^{-10}$ for $\DV$, and the clones reproduce the victims to $\fid\le1.7\times10^{-16}$, the rounding level of double precision. With $m=800$ every adapter is still recovered. Six adapters reach the floor from the first pools, two more after the re-seeding step, and the last two after two and three fresh pools, drawn because the stall survived re-seeding. Re-seeding along random directions instead of the spectral one also reaches the floor, as Appendix~\ref{app:layers} reports. Figure~\ref{fig:layers} shows that recovery is uniform across depth and that both increments are needed: clones carrying only $\hDQ$ keep $\fid=0.77$--$0.84$ and clones carrying only $\hDV$ $0.21$--$0.26$.

\paragraph{Higher rank and a second model.} Three adapters each of rank four and eight on both projections are recovered by the same procedure, with $m=1200$ and $2400$ prompts in the per-layer stage, to $\err_Q\le3.6\times10^{-7}$ and $\err_V\le5\times10^{-10}$, with clones at $\fid\le4.3\times10^{-16}$; one rank-four adapter stalled in the value-direction stage at layer $11$ and was re-seeded as in Section~\ref{sec:method}. On Llama-3.2-1B the chain recovers three adapters of all sixteen layers with $m=2900$ prompts, above the bound $m\ge d=2048$, to $\err_Q\le1.3\times10^{-5}$, $\err_V\le4.6\times10^{-8}$ and $\fid\le6\times10^{-17}$. Grouped-query attention changes only the width of the value side, and rotary positions enter the right probes as a known rotation of the keys. The first three layers stop at $10^{-6}$ to $5\times10^{-5}$ because their input normalisation has near-zero gains on $74$, $12$ and $3$ coordinates, whose rows of the increment the output cannot express; weighted by the gains they sit at the floor of the other layers.

\paragraph{Reduced arithmetic precision.} With fp32 arithmetic the same chain, with its thresholds raised to the residual floor of the regime, recovers the adapters $\mathcal{A}_1$ to $\mathcal{A}_5$, and in the mixed configuration all ten, to between $0.9\times10^{-3}$ and $3.7\times10^{-3}$, with $\fid$ between $1.6\times10^{-8}$ and $1.1\times10^{-6}$. Two adapters need re-seeding and two need fresh pools, and on one of them three fresh pools stall as well, with solutions that disagree on a single layer, which re-seeding frees. These clones are three orders of magnitude above the victim's own redeployment noise, $\fid_{\mathrm{redeploy}}=1.5\times10^{-10}$ in fp32. The gap to the information bound of $1.3\times10^{-6}$ is a conditioning problem we leave open.

\begin{table}[t]
\caption{Whole-adapter recovery, worst case over the $N$ adapters of a row. Floor of the regime: errors at most $10^{-4}$ (fp64), the noise floor (fp32, mixed), $\fid/\fid_{\mathrm{redeploy}}$ (bf16).}
\label{tab:main}
\begin{center}
\scriptsize
\setlength{\tabcolsep}{3pt}
\renewcommand{\arraystretch}{1.0}
\begin{tabular}{lcl ccc c r l}
\toprule
Model & $r$ & Interface & \textcolor{qcol}{$\err_Q$} & \textcolor{vcol}{$\err_V$} & $\err$ & $\fid$ & Queries & Floor reached \\
\midrule
\tabgroup{9}{Two-token chain, fp64 arithmetic} \\
GPT-2 small  & 1 & full & \textcolor{qcol}{$3.0{\times}10^{-8}$} & \textcolor{vcol}{$2.4{\times}10^{-10}$} & $2.3{\times}10^{-8}$ & $1.7{\times}10^{-16}$ & $5000^{\S}$ & rounding, $10/10$\,\yesmark \\
GPT-2 small  & 4 & full & \textcolor{qcol}{$3.5{\times}10^{-7}$} & \textcolor{vcol}{$4.7{\times}10^{-10}$} & $2.3{\times}10^{-7}$ & $1.8{\times}10^{-16}$ & $5000$ & rounding, $3/3$\,\yesmark \\
GPT-2 small  & 8 & full & \textcolor{qcol}{$3.6{\times}10^{-7}$} & \textcolor{vcol}{$3.5{\times}10^{-10}$} & $2.5{\times}10^{-7}$ & $4.3{\times}10^{-16}$ & $23{,}000$ & rounding, $3/3$\,\yesmark \\
Llama-3.2-1B & 1 & full & \textcolor{qcol}{$1.3{\times}10^{-5}$} & \textcolor{vcol}{$4.6{\times}10^{-8}$} & $1.2{\times}10^{-5}$ & $6.1{\times}10^{-17}$ & $8500^{\S}$ & rounding, $3/3$\,\yesmark \\
\tabgroup{9}{Direct fit, fp64 arithmetic} \\
GPT-2 small  & 1 & top-$20$ & \textcolor{qcol}{$1.2{\times}10^{-12}$} & \textcolor{vcol}{$2.7{\times}10^{-13}$} & $9.6{\times}10^{-13}$ & $1.5{\times}10^{-17}$ & $10{,}500$ & rounding, $1/1$\,\yesmark \\
GPT-2 small  & 1 & top-$5$  & \textcolor{qcol}{$6.7{\times}10^{-13}$} & \textcolor{vcol}{$2.1{\times}10^{-13}$} & $5.3{\times}10^{-13}$ & $2.3{\times}10^{-17}$ & $40{,}500$ & rounding, $1/1$\,\yesmark \\
\tabgroup{9}{Two-token chain, reduced precision} \\
GPT-2 small  & 1 & full, fp32  & \textcolor{qcol}{$3.6{\times}10^{-3}$} & \textcolor{vcol}{$4.4{\times}10^{-4}$} & $2.7{\times}10^{-3}$ & $1.1{\times}10^{-6}$ & $5000$ & noise $10^{-3}$, $5/5$\,\yesmark \\
GPT-2 small  & 1 & full, mixed & \textcolor{qcol}{$4.9{\times}10^{-3}$} & \textcolor{vcol}{$4.4{\times}10^{-4}$} & $3.7{\times}10^{-3}$ & $5.0{\times}10^{-7}$ & $5000^{\S}$ & noise $10^{-3}$, $10/10$\,\yesmark \\
\tabgroup{9}{Direct fit, bf16 arithmetic} \\
GPT-2 small  & 1 & full & \textcolor{qcol}{$0.15$} & \textcolor{vcol}{$0.059$} & $0.12$ & $3.4{\times}10^{-2}$ & $10{,}500$ & $1.06\times$ redeployment \\
GPT-2 (vLLM) & 1 & full$^{\dagger}$ & \textcolor{qcol}{$0.20$} & \textcolor{vcol}{$0.060$} & $0.155$ & $3.4{\times}10^{-2}$ & $10{,}500$ & $1.06\times$ redeployment \\
Llama-3.2-1B & 1 & top-$20$ all pos.$^{\ddagger}$ & \textcolor{qcol}{$0.59$} & \textcolor{vcol}{$0.25$} & $0.54$ & $2.6{\times}10^{-3}$ & $3000$ & $1.28$--$1.77\times$ redeployment \\
\bottomrule
\end{tabular}
\par\smallskip{\scriptsize $^{\S}$Two adapters per row needed fresh pools after a stall: $15{,}000$ and $20{,}000$ prompts in fp64, $10{,}000$ and $20{,}000$ in mixed, and one Llama adapter a fresh two-token pool, $12{,}000$ prompts (Appendix~\ref{app:queries}). $^{\dagger}$Least squares, whose fidelity was measured. The ridge reaches $0.098$ (Table~\ref{tab:bf16}). $^{\ddagger}$Linearised at the true increment (Appendix~\ref{app:ridge}); prompts carry the deployment's beginning-of-sequence token; ratios over three adapters $1.28$/$1.27$, $1.28$/$1.28$ and $1.77$/$1.28$ at the held-out and the best strength (Table~\ref{tab:bf16}).\par}
\end{center}
\end{table}

\subsection{The direct fit}
\label{sec:expdirect}
\begin{figure}[t]
\begin{center}
\includegraphics{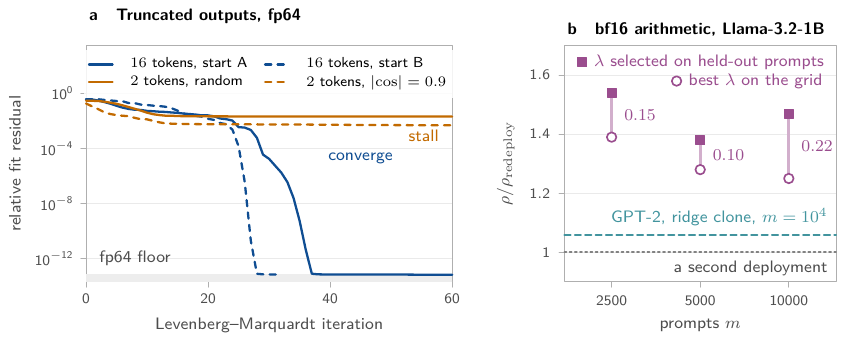}
\end{center}
\caption{What limits the direct fit. (a) Truncated outputs, fp64: fit residual of the query-side factors, $16$-token prompts from two random starts and $2$-token prompts from a random start and from $\lvert\cos\rvert=0.9$. (b) bf16, Llama-3.2-1B, A100, web prompts without the beginning-of-sequence token: $\fid/\fid_{\mathrm{redeploy}}$ at the best strength on the grid (open) and at the held-out choice (filled), values in Table~\ref{tab:bf16}.}
\label{fig:direct}
\end{figure}

\paragraph{Truncated outputs.}\label{sec:truncation}
Truncation to the $k$ largest log-probabilities, with logit bias disabled, does not protect the increment while the victim computes in double precision, but it changes what the attacker must send. It removes the mechanism used to recover the final projection of production models \citep{carlini2024stealing}, and the direct fit to two-token responses stops at a wrong solution with $\err_Q$ above $10$, from random factors and from a perturbed truth alike. With the value increment held fixed, top-$20$ outputs and $5000$ prompts from one generator, Figure~\ref{fig:direct}a isolates the prompt length as the cause: the direct fit of the query-side factors reaches the fp64 floor from two random starts when the prompts have $16$ tokens, and stalls when they have $2$, even when started at $\lvert\cos\rvert=0.9$ from the truth. On $16$-token prompts the direct fit recovers the whole adapter: with top-$20$ outputs and $10{,}000$ prompts all four factor sets of all twelve layers converge from random values to the rounding floor, and with top-$5$ outputs the solution on $20{,}000$ prompts still has a wrong first layer but reaches the floor when continued on $40{,}000$, as Table~\ref{tab:main} records. Truncation is paid for in prompts: $10{,}500$ at top-$20$ and $40{,}500$ at top-$5$.

\paragraph{bf16 arithmetic.}\label{sec:bf16}
bf16 arithmetic is the one interface choice that limits recovery in parameter space, and it does so through the noise it adds to every response. Storing the weights in bf16 while computing in higher precision only replaces the secret by its rounded value, which the attacker recovers after rounding its base the same way: the mixed rows of Table~\ref{tab:main} behave like fp32. Reducing the arithmetic precision adds noise to every response that grows with the mantissa step: in the attacker's observation space and relative to the increment's effect, $1$--$2\times10^{-6}$ under fp32 and mixed precision, $6\times10^{-3}$ under fp16, and $2.4$--$3.5\times10^{-2}$ under bf16. This part therefore uses the direct fit with the ridge and reads the results against $\fid_{\mathrm{redeploy}}$, and Appendix~\ref{app:more} characterises it.

\paragraph{GPT-2 small, in parameter space.} On the full-vocabulary interface with $16$-token prompts and $m=10^{4}$, the least-squares fit converges, from random factors and from the truth alike, to one point with $\err_Q=0.24$, $\err_V=0.12$ and $\err=0.20$. White noise of the same power would move the solution by only $0.046$: the bf16 noise is coherent with the weak directions of the Jacobian, a property of the arithmetic rather than of the adapter, and the attacker can neither average it away nor predict it from its own copy of the base. The ridge with $\lambda$ selected on held-out prompts reduces the error to $0.12$, and no direction weighting the attacker can compute does better.

\paragraph{GPT-2 small, in behaviour.} The error is nevertheless almost invisible in behaviour: the least-squares clone is $1.09$ times as far from the victim as a second deployment of the true increment, and the ridge clone $1.06$ times. The parameter error lies in directions the output distribution does not express. The same holds on a real server, with the increment merged into the bf16 weights and served by vLLM: least squares reaches $\err=0.155$, the ridge $0.098$, and the least-squares clone is $1.06$ times as far from the victim as a redeployment.

\paragraph{Truncation and bf16.} Together they stop recovery when only the read-out position is returned: with top-$20$ outputs the relative noise rises to $0.13$, the unregularised fit lands on a wrong solution, $\err_Q$ above $5$, the ridge still has $\err=0.48$ at $m=10^{4}$, and the error falls only as $m^{-0.28}$. Servers that also return the prompt positions' log-probabilities restore it, since every position is then a read-out: with $64$-token prompts and $m=10^{4}$ the ridge reaches $\err$ between $0.09$ and $0.11$ on three adapters, and the clone is at most $1.10$ times as far from the victim as a redeployment.

\paragraph{Llama-3.2-1B.} On Llama the whole-block error of the ridge solutions stays between $0.31$ and $0.54$, but most of it lies in directions no interface can identify (input effective dimension $10$--$29$ of $2048$, keys about two of $64$ per head). Weighted by the covariance of inputs and keys, the error is $0.05$--$0.09$ for $\DQ$ and $0.02$--$0.04$ for $\DV$, the part that the behaviour reflects. Figure~\ref{fig:direct}b gives the fidelity ratios, larger than GPT-2's because Llama's deployment noise band is $17\times$ narrower. With web prompts that lack the beginning-of-sequence token the deployment prepends, the ratio falls from $1.54$ at $m=2500$ to $1.25$ at $m=10^{4}$ at the best strength; with the token, three adapters reach $1.27$--$1.28$ at $m=2500$, and $1.28$, $1.28$ and $1.77$ at the held-out choice (Table~\ref{tab:main}).

\paragraph{The regularisation strength is the attacker's problem.} The held-out residual finds the best strength on two of the three adapters and on the third picks one past the knee of the curve, where the residual still falls by $0.2\%$ while the ratio goes from $1.34$ to $1.77$; without the beginning-of-sequence token it errs in both directions (Appendix~\ref{app:ridge}). The selector's error has no fixed sign and costs up to $38\%$.

\FloatBarrier
\section{Discussion}
\label{sec:discussion}
\paragraph{Implications for providers.} bf16 serving protects the parameters to one digit and the behaviour hardly at all. Withholding prompt-position log-probabilities and truncating the output cost nothing and, with bf16, stop the attack at these budgets, while rounding the returned values to $b$ decimals only moves the floor to about $5\times10^{1-b}$. Additive noise of $10^{-3}$ nats per log-probability stops the two-token chain, at a cost to every user of $10^{-6}$ of the fine-tune's effect (Appendix~\ref{app:defences}).

\paragraph{Limitations.} The attacker must know the base model, the modified projections and the rank. The direct fit runs end to end on GPT-2 at rank one only. The bf16 ridge solutions are linearised at the true increment (confirmed to $2$--$3\%$), and the fidelity ratios vary with the GPU by $4$--$6\%$. The largest model has $1.2$ billion parameters, and on Llama the held-out choice of the ridge strength costs $38\%$ on one adapter. The synthetic-secret comparison uses two secrets (Appendix~\ref{app:trained}).

\section{Conclusion}
\label{sec:conclusion}
A low-rank adapter served behind a log-probability interface can be recovered at the parameter level, and what decides whether it is recovered, and how, is the interface, not the size of the increment: whether legal prompts span the layer inputs, which output coordinates and positions the server returns, and at what precision the victim computes. Five thousand prompts determine an adapter in double precision, truncation only raises that number, and bf16 arithmetic leaves the clone within a few percent of a second deployment on GPT-2 and within $1.3$ to $1.8\times$ its noise on Llama.

\subsubsection*{Broader Impact Statement}
This work shows how to recover a proprietary fine-tuning increment from log-probability outputs, which could be used to copy a fine-tuned product. We report it so that providers know which interface choices protect an increment. The attack requires the full base model, and no third-party system was queried.

\bibliography{main}

@inproceedings{bhattamishra2026provably,
  title     = {Provably Learning Attention with Queries},
  author    = {Bhattamishra, Satwik and Shah, Kulin and Hahn, Michael and Kanade, Varun},
  booktitle = {Proceedings of the 43rd International Conference on Machine Learning (ICML)},
  year      = {2026}
}

@article{kim2026multihead,
  title   = {Provably Learning Multi-Head Attention with Queries},
  author  = {Kim, Sunyeop and Kim, Insung},
  journal = {arXiv preprint arXiv:2608.03294},
  year    = {2026}
}

@misc{wang2026cryptanalytic,
  title        = {Cryptanalytic Extraction of Multi-Head Softmax Attention Models},
  author       = {Wang, Sunan and Lei, Hao and Wei, Longxiang and Liu, Qun and Hu, Kai and Wang, Meiqin},
  howpublished = {Cryptology ePrint Archive, Paper 2026/1678},
  year         = {2026}
}

@misc{xu2026finiteprecision,
  title        = {Finite-Precision Error Analysis of Cryptanalytic Model Extraction},
  author       = {Xu, Duo and Zhang, Liu and Wang, Zilong},
  howpublished = {Cryptology ePrint Archive, Paper 2026/1943},
  year         = {2026}
}

@inproceedings{carlini2020cryptanalytic,
  title     = {Cryptanalytic Extraction of Neural Network Models},
  author    = {Carlini, Nicholas and Jagielski, Matthew and Mironov, Ilya},
  booktitle = {Advances in Cryptology -- CRYPTO 2020},
  year      = {2020},
  publisher = {Springer}
}

@inproceedings{jagielski2020high,
  title     = {High Accuracy and High Fidelity Extraction of Neural Networks},
  author    = {Jagielski, Matthew and Carlini, Nicholas and Berthelot, David and Kurakin, Alex and Papernot, Nicolas},
  booktitle = {29th USENIX Security Symposium},
  year      = {2020}
}

@inproceedings{canales2024polynomial,
  title     = {Polynomial Time Cryptanalytic Extraction of Neural Network Models},
  author    = {Canales-Mart{\'\i}nez, Isaac A. and Ch{\'a}vez-Saab, Jorge and Hambitzer, Anna and Rodr{\'\i}guez-Henr{\'\i}quez, Francisco and Satpute, Nitin and Shamir, Adi},
  booktitle = {Advances in Cryptology -- EUROCRYPT 2024},
  year      = {2024},
  publisher = {Springer}
}

@inproceedings{carlini2025hardlabel,
  title     = {Polynomial Time Cryptanalytic Extraction of Deep Neural Networks in the Hard-Label Setting},
  author    = {Carlini, Nicholas and Ch{\'a}vez-Saab, Jorge and Hambitzer, Anna and Rodr{\'\i}guez-Henr{\'\i}quez, Francisco and Shamir, Adi},
  booktitle = {Advances in Cryptology -- EUROCRYPT 2025},
  year      = {2025},
  publisher = {Springer}
}

@inproceedings{chen2024hardlabel,
  title     = {Hard-Label Cryptanalytic Extraction of Neural Network Models},
  author    = {Chen, Yi and Dong, Xiaoyang and Guo, Jian and Shen, Yantian and Wang, Anyu and Wang, Xiaoyun},
  booktitle = {Advances in Cryptology -- ASIACRYPT 2024},
  year      = {2024},
  publisher = {Springer}
}

@inproceedings{liu2026navigating,
  title     = {Navigating the Deep: End-to-End Extraction on Deep Neural Networks},
  author    = {Liu, Haolin and Siproudhis, Adrien and Experton, Samuel and Lorenz, Peter and Boura, Christina and Peyrin, Thomas},
  booktitle = {Advances in Cryptology -- EUROCRYPT 2026},
  year      = {2026},
  publisher = {Springer}
}

@misc{asselineau2026nonlinear,
  title        = {Cryptanalytic Extraction of Deep Neural Networks with Non-Linear Activations},
  author       = {Asselineau, Roderick and Derbez, Patrick and Fouque, Pierre-Alain and Minaud, Brice},
  howpublished = {Cryptology ePrint Archive, Paper 2026/253},
  year         = {2026}
}

@inproceedings{tramer2016stealing,
  title     = {Stealing Machine Learning Models via Prediction {APIs}},
  author    = {Tram{\`e}r, Florian and Zhang, Fan and Juels, Ari and Reiter, Michael K. and Ristenpart, Thomas},
  booktitle = {25th USENIX Security Symposium},
  year      = {2016}
}

@inproceedings{orekondy2019knockoff,
  title     = {Knockoff Nets: Stealing Functionality of Black-Box Models},
  author    = {Orekondy, Tribhuvanesh and Schiele, Bernt and Fritz, Mario},
  booktitle = {IEEE/CVF Conference on Computer Vision and Pattern Recognition (CVPR)},
  year      = {2019}
}

@inproceedings{krishna2020thieves,
  title     = {Thieves on {S}esame {S}treet! {M}odel Extraction of {BERT}-based {APIs}},
  author    = {Krishna, Kalpesh and Tomar, Gaurav Singh and Parikh, Ankur P. and Papernot, Nicolas and Iyyer, Mohit},
  booktitle = {International Conference on Learning Representations (ICLR)},
  year      = {2020}
}

@inproceedings{zanella2021greybox,
  title     = {Grey-box Extraction of Natural Language Models},
  author    = {Zanella-B{\'e}guelin, Santiago and Tople, Shruti and Paverd, Andrew and K{\"o}pf, Boris},
  booktitle = {Proceedings of the 38th International Conference on Machine Learning (ICML)},
  year      = {2021}
}

@inproceedings{carlini2024stealing,
  title     = {Stealing Part of a Production Language Model},
  author    = {Carlini, Nicholas and Paleka, Daniel and Dvijotham, Krishnamurthy Dj and Steinke, Thomas and Hayase, Jonathan and Cooper, A. Feder and Lee, Katherine and Jagielski, Matthew and Nasr, Milad and Conmy, Arthur and Yona, Itay and Wallace, Eric and Rolnick, David and Tram{\`e}r, Florian},
  booktitle = {Proceedings of the 41st International Conference on Machine Learning (ICML)},
  year      = {2024}
}

@inproceedings{finlayson2024logits,
  title     = {Logits of {API}-Protected {LLMs} Leak Proprietary Information},
  author    = {Finlayson, Matthew and Swayamdipta, Swabha and Ren, Xiang},
  booktitle = {First Conference on Language Modeling (COLM)},
  year      = {2024}
}

@inproceedings{hu2022lora,
  title     = {{LoRA}: Low-Rank Adaptation of Large Language Models},
  author    = {Hu, Edward J. and Shen, Yelong and Wallis, Phillip and Allen-Zhu, Zeyuan and Li, Yuanzhi and Wang, Shean and Wang, Lu and Chen, Weizhu},
  booktitle = {International Conference on Learning Representations (ICLR)},
  year      = {2022}
}

@inproceedings{sheng2024slora,
  title     = {{S-LoRA}: Serving Thousands of Concurrent {LoRA} Adapters},
  author    = {Sheng, Ying and Cao, Shiyi and Li, Dacheng and Hooper, Coleman and Lee, Nicholas and Yang, Shuo and Chou, Christopher and Zhu, Banghua and Zheng, Lianmin and Keutzer, Kurt and Gonzalez, Joseph E. and Stoica, Ion},
  booktitle = {Proceedings of Machine Learning and Systems (MLSys)},
  year      = {2024}
}

@article{biderman2024lora,
  title   = {{LoRA} Learns Less and Forgets Less},
  author  = {Biderman, Dan and Portes, Jacob and Ortiz, Jose Javier Gonzalez and Paul, Mansheej and Greengard, Philip and Jennings, Connor and King, Daniel and Havens, Sam and Chiley, Vitaliy and Frankle, Jonathan and Blakeney, Cody and Cunningham, John P.},
  journal = {Transactions on Machine Learning Research},
  year    = {2024},
  note    = {Featured Certification}
}

@inproceedings{shuttleworth2024lora,
  title     = {{LoRA} vs Full Fine-tuning: An Illusion of Equivalence},
  author    = {Shuttleworth, Reece and Andreas, Jacob and Torralba, Antonio and Sharma, Pratyusha},
  booktitle = {Advances in Neural Information Processing Systems 38 (NeurIPS)},
  year      = {2025}
}

@inproceedings{horwitz2024recovering,
  title     = {Recovering the Pre-Fine-Tuning Weights of Generative Models},
  author    = {Horwitz, Eliahu and Kahana, Jonathan and Hoshen, Yedid},
  booktitle = {Proceedings of the 41st International Conference on Machine Learning (ICML)},
  year      = {2024}
}

@inproceedings{vasani2025phlora,
  title     = {{PHLoRA}: Data-Free Post-Hoc Low-Rank Adapter Extraction from Full-Rank Checkpoint},
  author    = {Vasani, Bhoomit and FitzGerald, Jack and Fang, Anjie and Vaish, Sushmit},
  booktitle = {Findings of the Association for Computational Linguistics: IJCNLP-AACL 2025},
  year      = {2025}
}

@inproceedings{goel2025learning,
  title     = {Learning to Interpret Weight Differences in Language Models},
  author    = {Goel, Avichal and Kim, Yoon and Shavit, Nir and Wang, Tony T.},
  booktitle = {International Conference on Learning Representations (ICLR)},
  year      = {2026}
}

@article{kueng2017low,
  title   = {Low Rank Matrix Recovery from Rank One Measurements},
  author  = {Kueng, Richard and Rauhut, Holger and Terstiege, Ulrich},
  journal = {Applied and Computational Harmonic Analysis},
  volume  = {42},
  number  = {1},
  pages   = {88--116},
  year    = {2017}
}

@article{kabanava2016stable,
  title   = {Stable Low-Rank Matrix Recovery via Null Space Properties},
  author  = {Kabanava, Maryia and Kueng, Richard and Rauhut, Holger and Terstiege, Ulrich},
  journal = {Information and Inference: A Journal of the IMA},
  volume  = {5},
  number  = {4},
  pages   = {405--441},
  year    = {2016}
}

@article{rauhut2017lowrank,
  title   = {Low-Rank Matrix Recovery via Rank One Tight Frame Measurements},
  author  = {Rauhut, Holger and Terstiege, Ulrich},
  journal = {Journal of Fourier Analysis and Applications},
  volume  = {25},
  number  = {2},
  pages   = {588--593},
  year    = {2019}
}

@inproceedings{wang2025stolenlora,
  title     = {{StolenLoRA}: Exploring {LoRA} Extraction Attacks via Synthetic Data},
  author    = {Wang, Yixu and Teng, Yan and Wang, Yingchun and Ma, Xingjun},
  booktitle = {IEEE/CVF International Conference on Computer Vision (ICCV)},
  year      = {2025}
}

@article{qi2026various,
  title   = {Cryptanalytic Extraction of Neural Networks with Various Activation Functions},
  author  = {Qi, Xiaokang and Lei, Hao and Wei, Longxiang and Sun, Xiaohan and Wang, Meiqin},
  journal = {IACR Transactions on Symmetric Cryptology},
  volume  = {2026},
  number  = {1},
  pages   = {468--505},
  year    = {2026}
}

@misc{sun2026cnn,
  title        = {Cryptanalytic Extraction of Convolutional Neural Networks},
  author       = {Sun, Xiaohan and Lei, Hao and Wei, Longxiang and Qi, Xiaokang and Hu, Kai and Wang, Meiqin and Wang, Wei},
  howpublished = {Cryptology ePrint Archive, Paper 2026/139},
  year         = {2026}
}

@misc{wei2026rnn,
  title        = {Beyond Feedforward Networks: Cryptanalytic Extraction of {RNNs}},
  author       = {Wei, Longxiang and Lei, Hao and Qi, Xiaokang and Sun, Xiaohan and Gao, Lei and Hu, Kai and Wang, Wei and Wang, Meiqin},
  howpublished = {Cryptology ePrint Archive, Paper 2026/168},
  year         = {2026}
}

@inproceedings{stanton2021does,
  title     = {Does Knowledge Distillation Really Work?},
  author    = {Stanton, Samuel and Izmailov, Pavel and Kirichenko, Polina and Alemi, Alexander A. and Wilson, Andrew Gordon},
  booktitle = {Advances in Neural Information Processing Systems 34 (NeurIPS)},
  year      = {2021}
}

@inproceedings{nasr2019comprehensive,
  title     = {Comprehensive Privacy Analysis of Deep Learning: Passive and Active White-box Inference Attacks against Centralized and Federated Learning},
  author    = {Nasr, Milad and Shokri, Reza and Houmansadr, Amir},
  booktitle = {IEEE Symposium on Security and Privacy (S\&P)},
  year      = {2019}
}

@inproceedings{carlini2021extracting,
  title     = {Extracting Training Data from Large Language Models},
  author    = {Carlini, Nicholas and Tram{\`e}r, Florian and Wallace, Eric and Jagielski, Matthew and Herbert-Voss, Ariel and Lee, Katherine and Roberts, Adam and Brown, Tom and Song, Dawn and Erlingsson, {\'U}lfar and Oprea, Alina and Raffel, Colin},
  booktitle = {30th USENIX Security Symposium},
  year      = {2021}
}

@inproceedings{qi2024finetuning,
  title     = {Fine-tuning Aligned Language Models Compromises Safety, Even When Users Do Not Intend To!},
  author    = {Qi, Xiangyu and Zeng, Yi and Xie, Tinghao and Chen, Pin-Yu and Jia, Ruoxi and Mittal, Prateek and Henderson, Peter},
  booktitle = {International Conference on Learning Representations (ICLR)},
  year      = {2024}
}

@inproceedings{arditi2024refusal,
  title     = {Refusal in Language Models Is Mediated by a Single Direction},
  author    = {Arditi, Andy and Obeso, Oscar and Syed, Aaquib and Paleka, Daniel and Panickssery, Nina and Gurnee, Wes and Nanda, Neel},
  booktitle = {Advances in Neural Information Processing Systems 37 (NeurIPS)},
  year      = {2024}
}

@inproceedings{zeng2024huref,
  title     = {{HuRef}: Human-Readable Fingerprint for Large Language Models},
  author    = {Zeng, Boyi and Wang, Lizheng and Hu, Yuncong and Xu, Yi and Zhou, Chenghu and Wang, Xinbing and Yu, Yu and Lin, Zhouhan},
  booktitle = {Advances in Neural Information Processing Systems 37 (NeurIPS)},
  year      = {2024}
}

@inproceedings{nikolic2025model,
  title     = {Model Provenance Testing for Large Language Models},
  author    = {Nikoli{\'c}, Ivica and Baluta, Teodora and Saxena, Prateek},
  booktitle = {Advances in Neural Information Processing Systems 38 (NeurIPS)},
  year      = {2025}
}
\bibliographystyle{tmlr}

\appendix
\section{Derivations and the fidelity law}
\label{app:derivations}
\subsection{Two-token prompts}
Consider a prompt of two tokens $(\tau_1,\tau_2)$ and a decoder-only Transformer with causal attention. In every layer, position~$1$ attends only to itself, so its attention weight is $1$ whatever the scores are, and its hidden state does not depend on any query projection. The read-out position~$2$ attends over positions~$1$ and~$2$. For head $j$ of layer $\ell$ with scores $s_1$ and $s_2$, the softmax over two positions is
\begin{equation}
(1-\alpha,\ \alpha),\qquad \alpha=\frac{1}{1+e^{-(s_2-s_1)}},
\label{eq:twosoftmax}
\end{equation}
so the head has one free weight $\alpha^{(\ell)}_j$, and the score difference follows from it as $s_2-s_1=\log\alpha-\log(1-\alpha)$.

The scores are $s_p=q_j\cdot k_{p,j}/\sqrt h$, where the query $q_j=\probe^{\top}W_Q^{(\ell)}[:,j]$ is formed from the layer input $\probe$ at the read-out position and $k_{p,j}$ is the key of position $p$ in head $j$. The increment $\DQl{\ell}$ changes the query by $\probe^{\top}\DQl{\ell}[:,j]$ and leaves the keys unchanged, so the score difference moves by
\begin{equation}
\Delta(s_2-s_1)=\frac{1}{\sqrt h}\,\probe^{\top}\DQl{\ell}\,\vk_j,
\end{equation}
where $\vk_j\in\mathbb{R}^{d}$ carries $k_{2,j}-k_{1,j}$ on the coordinates of head $j$ and zeros elsewhere. Multiplied by $\sqrt h$, this is the bilinear measurement \eqref{eq:bilinear}, with $\probe$ the left probe and $\vk_j$ the right probe. The base model's score difference is known to the attacker, so the measurement is the recovered score difference minus the base's, scaled by $\sqrt h$.

\subsection{The attention weights determine the response}
The attention output of head $j$ at the read-out position is $(1-\alpha_j)v_{1,j}+\alpha_j v_{2,j}$, where the value vectors $v_{p,j}$ depend on the layer input and on the value projection but not on the query projection. The output projection, the feed-forward block and all later layers act on these outputs. The query increments of all layers therefore reach the response only through the $LH$ weights $\alpha^{(\ell)}_j$, and two settings of $\{\DQl{\ell}\}$ that induce the same weight at every head produce the same response, which is the statement of Section~\ref{sec:sufficient}. The attacker accordingly models the victim as its own copy of the base in which the weight of each head at the read-out position is a free scalar, with the value increments entering as described next.

\subsection{The value side}
The value increment $\DVl{\ell}=A_V^{(\ell)}B_V^{(\ell)}$ changes the value vector of position $p$ by $\probe_p^{\top}\DVl{\ell}=(\probe_p^{\top}A_V^{(\ell)})\,B_V^{(\ell)}$, where $\probe_p$ is the layer input at position $p$. The coefficient vector $c_p=\probe_p^{\top}A_V^{(\ell)}\in\mathbb{R}^{r}$ is a scalar for rank one and differs from prompt to prompt, whereas the rows $B_V^{(\ell)}$ are common to every prompt and every position. Both positions matter. Position~$1$ receives $c_1B_V^{(\ell)}$ with weight $1$, and the read-out position receives $(1-\alpha_j)c_1+\alpha_jc_2$ times the part of $B_V^{(\ell)}$ on the coordinates of head $j$. The attacker's model of one prompt therefore has $LH$ attention weights and $2L$ value coefficients as per-prompt unknowns, and the rows $B_V^{(\ell)}$ of all layers as unknowns shared by every prompt. Once the rows are fixed, the coefficients of a prompt are recovered together with its attention weights, and each recovered coefficient is a linear equation $c_p=\probe_p^{\top}A_V^{(\ell)}$ in the input-side factor. Two positions give two such equations per prompt and layer, so $m$ prompts give $2m$ equations in the $dr$ unknowns of $A_V^{(\ell)}$, which we solve by least squares.

\subsection{The read-out map}
Write $F_i(\alpha,c)$ for the log-probability vector that the attacker's model returns for prompt $i$ at the read-out position, as a function of the $LH$ attention weights $\alpha$ and the $2L$ value coefficients $c$, with the shared rows held fixed. A log-probability vector does not change when a constant is added to the logits. We therefore compare $F_i$ with the victim's response $r_i$ through differences to a reference token, and remove the component along the all-ones vector from the residual $F_i(\alpha,c)-r_i$ and from its Jacobian, which is equivalent to fitting an intercept. The per-prompt problem has $LH+2L$ unknowns and $\lvert\vocab\rvert-1$ equations, and the Jacobian is computed exactly by automatic differentiation. We do not rely on global invertibility of $F_i$. A solution is judged by two quantities the attacker can compute: the relative residual $\lVert F_i(\hat\alpha,\hat c)-r_i\rVert/\lVert r_i-r_i^{0}\rVert$, where $r_i^{0}$ is the base model's response to the same prompt, and the error bar of each coordinate derived from the Jacobian at the solution. Appendix~\ref{app:solver} defines both and gives the thresholds.

\subsection{Gauge and reported errors}
The factorisation $\Delta=AB$ is invariant under $A\to AG$, $B\to G^{-1}B$ for every invertible $G\in\mathbb{R}^{r\times r}$, so the factors are not identifiable and the product is. A rank-$r$ increment of a $d\times d$ block has $r(2d-r)$ free parameters, the dimension of the set of factor pairs modulo this group. The solvers of Appendix~\ref{app:solver} alternate between the two factors or act on the product, and they fix the gauge only where a solver needs it, by normalising one factor after every iteration. Every error in the paper is computed on products. We do not project the recovered product onto the span of the probes before computing the error, so a part of the increment that the probes do not observe counts as error in full, which is the whole-block error of Section~\ref{sec:metrics}.

\begin{figure}[h]
\begin{center}
\includegraphics{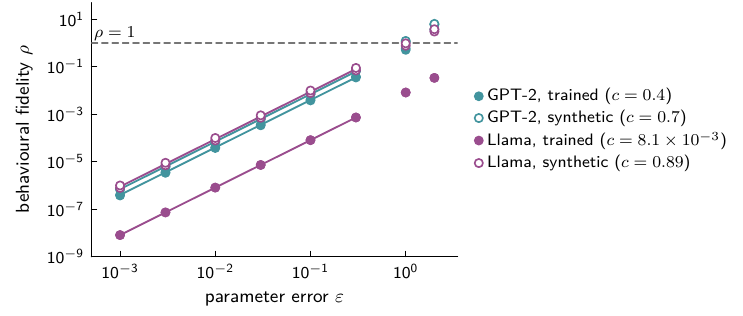}
\end{center}
\caption{Fidelity against parameter error for a clone of a whole adapter carrying a random perturbation of relative norm $\err$ (two draws per configuration). Lines: $c\,\err^{2}$ over $\err\le0.3$, with $c$ the median of $\fid/\err^{2}$ there. The law is quadratic in every configuration up to $\err=0.3$, and only $c$ depends on the model and the secret.}
\label{fig:fidelity}
\end{figure}

\paragraph{Fidelity law.} To relate the two measures, we add a fixed random perturbation of relative norm $\err$ to the true increment of a whole adapter, Gaussian in every entry of both blocks, and measure the fidelity of the resulting clone, shown in Figure~\ref{fig:fidelity} for two draws of the perturbation. In every configuration $\fid\approx c\,\err^{2}$ up to $\err=0.3$, with $\fid/\err^{2}$ constant within $1$ to $13\%$ along each curve and the two draws within $1$ to $27\%$ of each other: $c\approx0.40$ for a trained adapter on GPT-2 and $0.70$ for a synthetic rank-one increment of the same per-layer norms, and $c\approx8.1\times10^{-3}$ for a trained adapter on Llama-3.2-1B and $0.89$ for a synthetic one. Beyond $\err=0.3$ the ratio rises, to $0.9$ at $\err=2$ for the trained GPT-2 adapter, so $\fid$ grows faster than quadratically there, while on Llama it stays within $5\%$ of $c$ up to $\err=2$. The constant depends on the model and on the secret, largely through the denominator of $\fid$: the synthetic Llama increment moves the served distribution $80$ times less than the trained one of equal norm ($\mathrm{KL}$ of $6.4\times10^{-3}$ against $0.51$ nats), so the same perturbation is a larger fraction of its effect. The dependence on $\err$ is quadratic and $\fid$ has no threshold. For a trained GPT-2 adapter, $\err=0.1$ gives $\fid\approx4\times10^{-3}$: the clone is about $250$ times closer to the victim than the base is.

\section{Identifiability proof and solver details}
\label{app:solver}
The proof of Proposition~\ref{prop:span} is given with its statement. This appendix proves the claim about the first layer and then specifies every step of Algorithm~\ref{alg:chain} as it is run in the experiments, with the thresholds that were fixed before the victim's responses were collected.

\subsection{The probes of the first layer}
In the first layer, the input to attention at the read-out position is the layer normalisation of the token embedding of $\tau_2$ plus the position embedding of position~$2$, where the model has one. It depends on $\tau_2$ alone, so two prompts with the same last token have the same probe, and $\operatorname{rank}(U_1)$ is at most the number of distinct last tokens among the $m$ prompts. Drawing last tokens with replacement from the vocabulary produces repeats, and each repeat removes one direction from the span. Drawing them without replacement gives $m$ distinct probes for every $m\le d$, and then the condition $\operatorname{rank}(U_1)=d$ of Proposition~\ref{prop:span} is met at exactly $m=d$. Models with rotary position encoding have no additive position embedding, and the statement holds unchanged. In deeper layers the input at the read-out position depends on both tokens through attention, and distinct prompts give distinct probes.

\subsection{Inversion of one response}
The unknowns of prompt $i$ are the $LH$ attention logits, one per head and parametrised so that the base model corresponds to zero shift, and the $2L$ value coefficients of Appendix~\ref{app:derivations}. We start from the base model's own weights and zero coefficients and apply Levenberg--Marquardt steps with the exact Jacobian. The damping is multiplied by $0.2$ after an accepted step and by $10$ after a rejected one. When no step of a round is accepted, the damping is reset once to its starting value, and the solve stops the second time this happens. The residual and the Jacobian are taken relative to a reference token with the common mode removed, as in Appendix~\ref{app:derivations}. Because the logits are a fixed linear function of the final hidden state, the attacker also projects the centred response onto the $d$-dimensional column space of the unembedding before solving. This loses nothing, since the two least-squares problems differ by a constant, and it reduces the residual from $\lvert\vocab\rvert-1$ to $d$ coordinates. The solve returns the relative residual of the prompt and, for every unknown $x_j$, the error bar
\begin{equation}
\mathrm{tsd}_j=\sigma\sqrt{\bigl[J^{+}J^{+\top}\bigr]_{jj}},\qquad \sigma=\frac{\lVert F_i(\hat x)-r_i\rVert}{\sqrt{\lvert\vocab\rvert-1}},
\label{eq:tsd}
\end{equation}
where $J^{+}$ is the pseudo-inverse of the Jacobian at the solution. It is the error that the residual, treated as noise of equal size on every coordinate of the response, induces on $x_j$ through the local sensitivity of the fit. Multiplied by $\sqrt h$, the error bar of a head's logit is the predicted error of that head's measurement.

\subsection{Selecting measurements}
A prompt is retained when its relative residual is at most $10^{-11}$. A pair of prompt and head is retained when the predicted error of its measurement is at most $10^{-8}$. The first rule removes prompts whose inversion stopped in a poor basin. The second removes measurements that a small residual does not protect, because the logit of that head is weakly determined by the response and a wrong value leaves the residual nearly unchanged.

\subsection{Per-layer low-rank recovery}
The retained measurements of a layer are solved jointly over its heads. We start from a spectral initialisation and run alternating least squares on the two factors for at most $3000$ iterations, stopping when the relative change of the product falls below $10^{-10}$. Before the solve, the attacker computes the singular values of the matrix of left probes of the retained prompts and counts those above $10^{-9}$ times the largest. If the count is below $d$, the layer is reported as not identifiable and no solve is attempted. The fit residual of a solution is the relative residual of the recovered product on the retained measurements. When it exceeds $10^{-8}$, the layer is re-solved by a block solver that works on the product directly and starts from the minimiser of the nuclear norm among the products that fit the measurements, computed by an accelerated proximal gradient method. The solution with the smaller fit residual is kept.

\subsection{Value directions}
The global fit is a damped least-squares fit of the increments of all layers to the pooled single-token and two-token responses. Its value rows initialise the variable-projection refinement, which uses $64$ fit prompts and $64$ held-out prompts from the two-token pool. Each round first re-solves the attention weights and value coefficients of every fit prompt from the base model's starting point with the rows held fixed, and then takes a damped Gauss--Newton step on the rows and the per-prompt unknowns together, with initial damping $10^{-6}$. After the step each row is normalised and the coefficients rescaled. The refinement stops when three consecutive rounds reduce the total residual by less than $1\%$, and after at most $30$ rounds. The rows are accepted when the median relative residual over the fit prompts and over the held-out prompts, each re-solved from the starting point with the rows fixed, are both at most $3\times10^{-12}$ for a victim computing in double precision.

\subsection{Re-seeding}
When the refinement stops above the acceptance level, the attacker forms, for each layer, the leading singular direction of the Jacobian of the residual with respect to that layer's row, made orthogonal to the current row. The two candidates of a layer rotate its row by $45^{\circ}$ towards and away from this direction, which gives $2L$ candidates. Each candidate is scored by the total residual after three rounds of the refinement above, and the refinement continues from the best candidate for at most $27$ further rounds, under the same stopping rule and the same acceptance test. Appendix~\ref{app:layers} compares this direction with a random one.

\paragraph{Fresh pools and the directed variant.} If the refinement still stops above the acceptance level, the attacker draws a fresh single-token and two-token pool of the same sizes and repeats the stage from the global fit. When several pools have stalled, their solutions are compared layer by layer through the absolute cosine between the recovered rows. The layer on which they disagree while every other layer agrees is re-seeded alone, along the eight leading singular directions instead of the first, which gives $16$ candidates, scored and continued as above. Both rules use only quantities the attacker computes.

\subsection{The input-side value factor}
With the rows fixed, the recovered coefficients of the retained two-token prompts give two linear equations per prompt and layer, one per position, in $A_V^{(\ell)}$. We solve them by unweighted least squares over the first $m$ retained prompts and set $\hDV^{(\ell)}=\hat A_V^{(\ell)}\hat B_V^{(\ell)}$.

\subsection{Victims at reduced precision}
At reduced precision the escalation threshold is raised to $10^{-3}$, the pair threshold is set to $1000$ times the median predicted error over the prompts that pass the residual rule, which the attacker can compute, and the acceptance level of the value directions is raised to the residual floor of that regime. The measurements of the per-layer stage are weighted by the inverse of their predicted error.

\subsection{The direct joint fit}
\label{app:joint}
The unknowns are the four factor sets of all layers, $P=L(3d+d_v)$ parameters, where $d_v$ is the width of the value side ($d$ for GPT-2, $512$ for Llama-3.2-1B). The attacker's model inserts the candidate factors into its copy of the base, runs the prompt, and returns, at each read-out position, the log-probabilities relative to a reference token on the coordinates the interface makes visible, centred over those coordinates. Centring makes the residual invariant to the normalisation of the returned vector, and for a truncated interface the visible coordinates are the $k$ tokens the victim returned, which the attacker knows from the response. The fit minimises the squared residual over all prompts and positions by Levenberg--Marquardt. Each step solves the Gauss--Newton system by conjugate gradients with Jacobian-vector and transposed-Jacobian-vector products computed by automatic differentiation through the forward pass, with at most $80$ inner iterations. The damping follows the same rule as the per-prompt inversion. The factors start from random Gaussian vectors with the input-side factors normalised, and each outer iteration re-solves the per-prompt residual exactly. The fit stops when the relative decrease of the residual stays below $10^{-4}$ for three consecutive iterations or when the held-out residual reaches the floor of the regime. For the top-$5$ interface the fit on $20{,}000$ prompts stopped above the floor with the first layer wrong, and its solution was used as the initial point of the fit on $40{,}000$ prompts, which reached the floor. Both decisions are visible to the attacker.

\subsection{Why two-token prompts do not suffice for the direct fit}
\label{app:basin}
The failure of the direct fit on two-token prompts under truncation is not a lack of information. With the value increment fixed, the query-side factors of all twelve layers of a GPT-2 adapter have $18{,}432$ parameters, of which $12$ are gauge. At the true increment, the Gauss--Newton matrix of the top-$20$, two-token objective over $5000$ prompts has $18{,}420$ eigenvalues above $10^{-12}$ of the largest, so every non-gauge direction is determined by the data. The spectrum is steep: $82$ eigenvalues exceed $10^{-2}$ of the largest, $4294$ exceed $10^{-4}$, $16{,}309$ exceed $10^{-6}$ and the smallest non-zero one is about $6\times10^{-11}$. The consequence is a small basin of attraction. Started at a cosine of $0.999$ to the true factors (relative error $6\%$) the fit returns to a residual of $1.7\times10^{-11}$ in $18$ iterations. Started at $0.99$ ($20\%$) it stalls at a residual of $4.9\times10^{-4}$ with the first layer wrong. Started at $0.9$ it lowers the residual from $0.11$ to $1.4\times10^{-2}$ while the parameter error grows from $0.62$ to between $1$ and $19$, and four random starts stop at residuals of $1.5$--$2.2\times10^{-2}$ with errors between $3.8$ and $9.6$. These are wrong solutions with lower residual than the neighbourhood of the truth, not local minima of a smooth bowl, and relaxing the objective to a smoothed version does not help: from starts at cosine $0.9$, $0.7$ and $0.5$ the relaxed fit leaves the truth monotonically while its residual keeps falling. Nor can the attacker isolate heads to simplify the problem: the share of a response's sensitivity carried by its most sensitive head has median $0.06$ and never exceeds $0.5$ over $2000$ prompts, so the effect of the increment is spread evenly over the $144$ heads. The mechanism of Section~\ref{sec:joint} explains the geometry: with two keys each head exposes one scalar, the product of an unknown scale with one projection of its input-side factor, and the sign and saturation of the softmax leave that scalar with several consistent values. With $16$ keys per head the same fit converges from random starts (Figure~\ref{fig:direct}a), and the prompts of $64$ tokens used in Section~\ref{sec:bf16} behave the same way.

\subsection{Ridge solutions and strength selection}
\label{app:ridge}
For victims that compute in bf16 the direct fit is replaced by its ridge-regularised form, $\sum_i\lVert F_i(\theta)-r_i\rVert^{2}+\lambda\lVert\theta\rVert^{2}$. The solutions reported in Section~\ref{sec:bf16} are computed by linearising $F_i$ at the true increment, forming the Gauss--Newton matrix $J^{\top}J$ of size $P\times P$ once, and solving $(J^{\top}J+\lambda I)\,\delta=-J^{\top}r-\lambda\theta$ for each strength on a grid $\lambda=\rho\,\lambda_{\max}$, with $\lambda_{\max}$ the largest eigenvalue of $J^{\top}J$ and $\rho$ spanning $3\times10^{-11}$ to $3\times10^{-8}$ in steps of a factor of about three, plus $\rho=0$ for least squares. For GPT-2 ($P=36{,}864$) the system is solved on the GPU, and for Llama ($P=106{,}496$, $85$ GB) by a Cholesky factorisation in host memory. On GPT-2 we checked that the least-squares solution so obtained is the point to which the nonlinear fit converges from random factors (same residual to four digits, same per-layer errors), and that the ridge solution at the selected strength agrees with the nonlinear ridge solution within $2\%$ of $\err$. On Llama, three Gauss--Newton rounds of the nonlinear ridge objective started from the selected linearised solution ($m=2500$, $64$-token prompts, all positions) move $\err_Q$ from $0.595$ to $0.612$ and leave $\err_V$ at $0.240$, while improving the held-out residual by $4\%$. The linearisation is therefore a computational shortcut and not a use of the truth. The strength is selected by the residual of each solution on the $500$ held-out prompts of the pool, computed with the exact forward pass. Section~\ref{sec:bf16} reports, for Llama at $m=10^{4}$, that this selection and the selection by the restricted KL divergence between the victim's and the clone's top-$20$ distributions on the same held-out prompts rank the strengths identically, both selecting $\rho=10^{-8}$ where $\rho=10^{-9}$ gives the better clone. The two solutions differ in held-out residual by $1.3\%$, within the sampling spread of $500$ prompts.

\subsection{Redeployment and implementation references}
\label{app:judge}
The references of Section~\ref{sec:metrics} are computed as follows. The victim is the base in the victim's precision with the true increment installed through the same hooks as the clone, evaluated one text at a time. $\fid_{\mathrm{redeploy}}$ installs the true increment in the same precision and evaluates the texts in batches of eight, which changes the batch composition and therefore the rounding of every kernel. $\fid_{\mathrm{impl}}$ installs the true increment in fp64. The clone is evaluated one text at a time, and additionally in batches of eight and in fp64. Evaluating the same increment one text at a time twice gives $\fid=0$ exactly, so batch composition is the only source of decorrelation in the measurement. The values depend on the GPU, since the kernels differ: for the Llama clones, ratios measured on an H200 are $4$--$6\%$ higher than on an A100, with the ordering of clones and the ratios between successive prompt counts preserved. All Llama ratios in the paper are from the A100.

\section{Query accounting in detail}
\label{app:queries}
\begin{table}[h]
\caption{Victim queries per adapter, by stage. All prompts are sent up front, and the later stages reuse the stored responses.}
\label{tab:queries}
\begin{center}
\small
\renewcommand{\arraystretch}{1.25}
\begin{tabular}{l l r l}
\toprule
Stage & Prompts used & New queries & Acceptance rule (attacker-visible) \\
\midrule
\tabicon{token1}{inkcol}\ Single-token pool & $2000$ fit $+$ $500$ held out & $2500$ & -- \\
\tabicon{tokens}{inkcol}\ Two-token pool & $2000$ fit $+$ $500$ held out & $2500$ & -- \\
\tabicon{directions}{vcol}\ Value directions & $64$ fit $+$ $64$ held out, reused & $0$ & held-out residual at the floor \\
\tabicon{layers}{inkcol}\ Per-layer recovery & first $m\le1200$ two-token, reused & $0$ & fit residual and $\operatorname{rank}(U_\ell)=d$ \\
\midrule
\textbf{Total} & & $\mathbf{5000}$ & \\
\bottomrule
\end{tabular}
\end{center}
\end{table}

Every prompt is generated and sent before any solve, and every prompt sent counts, including held-out prompts and prompts later discarded by the selection rules. No prompt is repeated, so averaging over repeated responses plays no part in the results. For one whole adapter with both increments the attacker sends two pools.

\begin{itemize}
\item \textbf{Single-token pool}, $2500$ prompts, of which $2000$ are fit prompts and $500$ are held out. In a single-token prompt the read-out position attends only to itself, so the response depends on the increment through the value side alone. These responses enter the global fit that initialises the value directions.
\item \textbf{Two-token pool}, $2500$ prompts, of which $2000$ are fit prompts and $500$ are held out. The global fit uses all fit prompts of both pools. The variable-projection refinement uses $64$ fit prompts and $64$ held-out prompts of this pool. The per-layer recovery and the least-squares solve for the input-side value factor use the first $m$ fit prompts of this pool, with $m\le1200$ in Table~\ref{tab:main}, and the rank check of each layer is computed on the prompts retained by the selection rules among them.
\end{itemize}
The total is $5000$ prompts per adapter whose value-direction stage passes on the first pools. The number $m$ varies the size of the per-layer stage only, so the counts for $m=800$, $1000$ and $1200$ in Section~\ref{sec:whole} describe the same $5000$ responses used to different extents, and the bound of Proposition~\ref{prop:span} constrains $m$, not the total.

\paragraph{Fresh pools.} When the value-direction stage stalls after re-seeding, the attacker draws a fresh single-token and two-token pool of the same sizes, $5000$ prompts in all, and repeats the stage. The per-layer stage then uses the pool that passed, and every pool sent is counted. In double precision this happened on $\mathcal{A}_9$ and $\mathcal{A}_{10}$, which cost $20{,}000$ and $15{,}000$ prompts, and in the mixed configuration on the same two adapters, which cost $20{,}000$ and $10{,}000$. The other adapters cost $5000$.

\paragraph{Other pools.} The rank-four adapters use pools of the same sizes. The rank-eight adapters use a single-token pool of $2500$ prompts and a two-token pool of $20{,}500$, of which the value-direction stage uses $768$ and the per-layer stage the next $2400$. With $H=12$ heads these counts overdetermine a rank-one layer about nine times at $m=1200$ and a rank-eight layer about twice at $m=2400$. The Llama adapter uses a single-token pool of $4000$ fit and $1000$ held-out prompts and a two-token pool of $3000$ fit and $500$ held-out prompts, with $m=2900$ in the per-layer stage. The direct fits of Sections~\ref{sec:truncation} and~\ref{sec:bf16} send one pool of longer prompts, $m$ fit prompts plus $500$ held out, with $m=10^{4}$ for the top-$20$ interface in fp64, $m=2\times10^{4}$ and $4\times10^{4}$ for top-$5$, $m=10^{4}$ for GPT-2 in bf16, and $m=2500$, $5000$ and $10^{4}$ for Llama in bf16, where the pools of successive sizes extend one another; the Llama bf16 row of Table~\ref{tab:main} uses a separate pool of $2500$ fit and $500$ held-out web windows of $63$ tokens prefixed by the beginning-of-sequence token. The vLLM experiment re-sends the $10{,}500$ prompts of the GPT-2 bf16 pool to the server.

\section{Experimental details}
\label{app:details}
\paragraph{Adapter training.} The data are the training split of WikiText-2 (raw, version 1). We keep paragraphs longer than $200$ characters and take the first $400$. Each is tokenised with the GPT-2 tokeniser, truncated to $64$ tokens and dropped if shorter than $8$ tokens. The first $16$ paragraphs form a validation set and the remainder the training set. In every layer the LoRA factors are added to the query and value blocks of the fused attention projection, and the key block is unchanged. One factor of each pair is initialised to zero and the other with standard deviation $0.02$. All $12\times4$ factor matrices are optimised jointly by Adam with learning rate $10^{-2}$ for $300$ steps, one paragraph per step in order, under the standard language-modelling cross-entropy. There is no early stopping and no checkpoint selection. The validation loss is $4.0063$ nats before training and, for $\mathcal{A}_1$ to $\mathcal{A}_{10}$, $3.7003$, $3.7395$, $3.7667$, $3.7596$, $3.7569$, $3.8305$, $3.8062$, $3.7567$, $3.7599$ and $3.7108$ nats after training. The seed fixes the initialisation and the data order, so retraining with the same seed in double precision on a CPU reproduces an adapter bit for bit.

The adapters of rank four and eight in Section~\ref{sec:whole} carry factors of that rank on both the query and the value block of every layer, trained from the seeds of $\mathcal{A}_1$ to $\mathcal{A}_3$ with the same data, initialisation, learning rate and number of steps. The three Llama-3.2-1B adapters are trained with the same recipe on the \texttt{q\_proj} and \texttt{v\_proj} projections of all sixteen layers, with the Llama tokeniser, and its value-side factors have the width of the key--value heads.

\paragraph{Higher rank and Llama-3.2-1B.} At rank $r$ the factors of a layer carry an $r\times r$ gauge, and the solvers of Appendix~\ref{app:solver} act on products or normalise one factor per iteration exactly as at rank one. The value directions $B_V^{(\ell)}$ are $r$ rows per layer, refined jointly, and the per-layer query solve has $r(2d-r)$ unknowns. The error of a recovered value direction scales with the inverse of its singular value relative to the leading one: over the $96$ directions of the first rank-eight adapter the log-log slope is $-1.07$, so the weakest directions sit one to two orders of magnitude above the floor of the strongest. On Llama-3.2-1B three details of the architecture enter the method. The $32$ query heads share $8$ key--value heads, so the value side of each layer is $512$ wide and the value directions are per key--value head, while the query-side measurements are formed per query head against the keys of its group. Rotary position embedding rotates queries and keys by position-dependent angles, so the right probe of the bilinear measurement \eqref{eq:bilinear} is the key difference rotated into the frame of the read-out position. Without this rotation the compiled measurements deviate from their true values by $9\times10^{-4}$, and with it by $3\times10^{-10}$. The reference implementation of the model evaluates the softmax, the RMS normalisation and the rotary embedding in single precision even when the weights are in double precision. The attacker's copy evaluates them in double precision, which lowers the floor of its forward pass from $3\times10^{-7}$ to the rounding level.

\paragraph{Evaluation text.} The behavioural fidelity $\fid$ is computed on the last $64$ paragraphs longer than $200$ characters of the same split, truncated to $64$ tokens. They do not overlap the $400$ paragraphs used for training and validation.

\paragraph{Prompt pools for the direct fit.} A prompt of $T$ tokens is generated by drawing its first token uniformly from the vocabulary and sampling the remaining $T-1$ tokens from the public base at temperature one, restricted to the $50$ most probable tokens at each step. The generic-text prompts of Section~\ref{sec:bf16} are windows of $64$ tokens cut at a random position from documents of a public web-text corpus (a shard of FineWeb-Edu), one window per document. The WikiText prompts are windows cut from paragraphs of the WikiText-2 training split that are disjoint from the $400$ training paragraphs and the $64$ evaluation paragraphs. Prompts are deduplicated, and held-out prompts are drawn from the same source.

\paragraph{Truncated interfaces.} The top-$k$ interface returns, at the read-out position, the $k$ tokens with the largest log-probability and their values. The attacker works with the values relative to a reference token and centred over the $k$ returned tokens, which removes the unknown normalisation. The all-position interface returns the same for every position of the prompt. Logit bias is disabled throughout.

\paragraph{The vLLM server.} The merged bf16 checkpoint is built by rounding the base weights to bf16 and adding the increment in bf16, so that the deployed secret is the rounded sum, and is served by vLLM $0.19.1$ on an L40S GPU in bf16, with the maximum number of returned log-probabilities set to the vocabulary size, prefix caching disabled and up to $64$ sequences per batch. Each prompt generates one token, and the log-probabilities of that position are read. The same prompts re-sent to the server returned bit-identical responses for $0.4\%$ of them, and the differences were $1.27$ times the size of the rounding noise itself.

\paragraph{Precision regimes.} The victim's forward pass is run in one of four regimes. In fp64 the weights and the arithmetic are in double precision. In fp32 the model is cast to single precision. In the mixed configuration the weights are rounded to bf16 and the arithmetic, including accumulation and the softmax, is in fp32. In bf16 throughout, weights and arithmetic are both in bf16, on the standard GPU kernels of the model library (A100 or H200) and, for the vLLM experiment, on the server's own kernels. The attacker always computes in fp64 and rounds its copy of the base to the victim's weight precision, so that the increment it recovers is the one deployed. In bf16 the deployed increment is the rounded sum of weights and increment minus the rounded weights, which differs from the trained increment by $9\times10^{-3}$ in relative norm and is what the attacker's model reproduces. The adapter factors are identical, bit for bit, across the four regimes, and only the victim's forward pass changes.

\paragraph{Reproducibility.} Every number in the paper comes from a stored prompt pool with the victim's responses, a stored recovered increment and an evaluation script, all of which accompany the paper. The fp64 experiments are deterministic up to the order of floating-point reductions: the same solve on the same data reaches the same solution, but its residual at the floor differs by tens of percent between thread counts and between GPU types ($7.6\times10^{-13}$ against $5.6\times10^{-13}$ with four and eight threads). For Llama-3.2-1B the forward passes of an H200 and an A100 agree to $1.5\times10^{-11}$ on the same victim, against $10^{-13}$ within one card, and all stages of one chain were run on one card type.

\section{Per-layer tables and ablations}
\label{app:layers}
\paragraph{Probe rank and conditioning across layers.} Table~\ref{tab:layerrank} gives, for the prompt counts of Figure~\ref{fig:querycost}, the rank and condition number of each layer's probe matrix $U_\ell$ and the part of $\DQl{\ell}$ that lies outside its span. Below $d$ the probe matrices are well conditioned, with condition numbers in the hundreds, but they span only an $m$-dimensional subspace, and the part of the increment outside it, about half at $m=500$, is a floor on the error of any solver. At $m=d$ the layers $2$--$12$ reach full rank, but the square probe matrix is ill conditioned, with condition numbers between $7\times10^{4}$ and $2.4\times10^{6}$, and the first layer stays rank deficient because $9$ of the $768$ last tokens are repeats. Sixteen more prompts give every layer full rank and lower the condition numbers by one to two orders of magnitude. The smallest $m$ at which all twelve layers have full rank is $778$ for $\mathcal{A}_1$ and $777$ for $\mathcal{A}_2$ and $\mathcal{A}_3$.

\begin{table}[h]
\caption{Probe rank and conditioning against prompt count, three GPT-2 adapters. Condition numbers: geometric mean over adapters, range over layers $2$--$12$. Outside span: relative norm of the part of $\DQl{\ell}$ outside the probes' span, range over adapters and layers. Last column: the resulting lower bound on $\err_Q$.}
\label{tab:layerrank}
\begin{center}
\small
\renewcommand{\arraystretch}{1.15}
\begin{tabular}{rrrrcccc}
\toprule
$m$ & \twoline{Distinct}{last tokens} & \twoline{Rank,}{layer 1} & \twoline{Rank,}{layers 2--12} & \twoline{$\operatorname{cond}(U_\ell)$,}{layers 2--12} & \twoline{Outside span,}{layer 1} & \twoline{Outside span,}{layers 2--12} & \twoline{Bound}{on $\err_Q$} \\
\midrule
$500$ & $494$ & $494$ & $500$ & $2.2\times10^{2}$--$4.6\times10^{2}$ & $0.49$--$0.55$ & $0.46$--$0.58$ & $0.53$ \\
$600$ & $594$ & $594$ & $600$ & $4.3\times10^{2}$--$8.8\times10^{2}$ & $0.38$--$0.41$ & $0.36$--$0.46$ & $0.41$ \\
$768$ & $759$ & $759$ & $768$ & $6.7\times10^{4}$--$2.4\times10^{6}$ & $0.044$--$0.077$ & $<10^{-14}$ & $0.017$--$0.032$ \\
$784$ & $774$ & $768$ & $768$ & $8.6\times10^{3}$--$1.7\times10^{5}$ & $<10^{-14}$ & $<10^{-14}$ & $<10^{-14}$ \\
$800$ & $790$ & $768$ & $768$ & $5.4\times10^{3}$--$1.3\times10^{5}$ & $<10^{-14}$ & $<10^{-14}$ & $<10^{-14}$ \\
\bottomrule
\end{tabular}
\end{center}
\end{table}

\paragraph{Last-token sampling.} The prompt pools of this paper were drawn with replacement over the legal tokens, which is why the first layer has $494$, $594$ and $759$ distinct probes at $m=500$, $600$ and $768$. Drawing the last tokens without replacement, an option of the prompt generator that costs nothing, gives the first layer $m$ distinct probes for every $m\le d$, and the query-side bound of Proposition~\ref{prop:span} is then attained at exactly $m=d$.

\paragraph{Spectral versus random re-seeding.} In Section~\ref{sec:whole} the refinement of the value directions of $\mathcal{A}_3$ stalls with a held-out residual of $1.7\times10^{-3}$, and re-seeding along the spectral direction frees it. To test whether the spectral direction is needed, we repeat the re-seeding step from the same stalled estimate with the spectral direction of each layer replaced by a random unit vector orthogonal to the current direction. We draw this vector three times and change nothing else. Each candidate rotates the direction of one layer by $45^\circ$ towards the new vector or away from it, which gives $24$ candidates. Each candidate is scored by its residual after three refinement iterations, and the refinement continues from the best one.

Table~\ref{tab:reseed} compares the four runs. All of them reach the floor, pass the acceptance test and end at the same estimate, with a median residual of $8.9\times10^{-13}$ on the fit prompts and $1.1\times10^{-12}$ on the held-out prompts. In every layer the sine of the angle between the recovered and the true direction is at most $5.4\times10^{-11}$. The spectral direction makes the screening sharper. Its best candidate lies on the stalled layer, with a residual $4$ to $11$ times lower than the best random candidate, whereas two of the random draws first select the neighbouring layer, whose rotation also frees the stalled one. The sharpness of the screening follows the alignment of the new vector with the true direction of the stalled layer. The number of iterations to the floor differs little. At this stall point, re-seeding therefore needs a perturbation and a choice among the candidates by their residual, and the spectral direction only makes the choice sharper.

\begin{table}[h]
\caption{Re-seeding the stalled value directions of $\mathcal{A}_3$ (stalled layer $6$) along the spectral direction and three random directions. Alignment: absolute cosine between the new vector and the true direction of layer $6$, used only in evaluation. Ranks are among the $24$ candidates.}
\label{tab:reseed}
\begin{center}
\small
\renewcommand{\arraystretch}{1.15}
\begin{tabular}{lccccc}
\toprule
Direction & Alignment & \twoline{Selected}{candidate} & \twoline{Residual after}{3 iterations} & \twoline{Best rank of a}{layer-6 candidate} & \twoline{Iterations}{to the floor} \\
\midrule
spectral       & $0.279$ & layer 6 & $1.22\times10^{-4}$ & $1$  & $6$ \\
random, draw 1 & $0.009$ & layer 5 & $1.32\times10^{-3}$ & $10$ & $7$ \\
random, draw 2 & $0.047$ & layer 5 & $9.70\times10^{-4}$ & $11$ & $7$ \\
random, draw 3 & $0.063$ & layer 6 & $5.45\times10^{-4}$ & $1$  & $6$ \\
\bottomrule
\end{tabular}
\end{center}
\end{table}

\section{Additional results}
\label{app:more}
\paragraph{Whole adapters in fp64.} For the first adapter the per-layer error at $m=1200$ lies between $2.1\times10^{-10}$ and $1.7\times10^{-8}$ for $\DQ$ and between $8.5\times10^{-12}$ and $3.5\times10^{-10}$ for $\DV$. The fit-residual escalation of Section~\ref{sec:lowrank} is triggered on at most one layer at $m=1200$ and on eight or nine layers per adapter at $m=800$, and every escalated layer reaches the floor. Six of the ten adapters reach the acceptance level from the first pools. The re-seeding step of Section~\ref{sec:chain} is triggered on $\mathcal{A}_3$ and $\mathcal{A}_7$, where the refinement of the value directions stalls, on $\mathcal{A}_3$ at a held-out residual of $1.7\times10^{-3}$. The step selects the stalled layer, the refinement then reaches the floor, and Appendix~\ref{app:layers} repeats it with random seeds. On $\mathcal{A}_9$ and $\mathcal{A}_{10}$ the stall survives re-seeding and fresh pools free them, the fourth pool of $\mathcal{A}_9$ and the third of $\mathcal{A}_{10}$, both at the variable-projection stage without re-seeding. In the mixed configuration the stalls fall on $\mathcal{A}_7$ and $\mathcal{A}_8$, freed by re-seeding, on $\mathcal{A}_{10}$, freed by one fresh pool followed by re-seeding, and on $\mathcal{A}_9$, where three fresh pools stall as well. The three stalled solutions of $\mathcal{A}_9$ have absolute cosines of $0.07$--$0.61$ between their rows of layer $4$ and of at least $0.94$ on every other layer. The directed re-seeding of Appendix~\ref{app:solver} on layer $4$ lowers the residual of one of its $16$ candidates by an order of magnitude, the others stay above the stalled value, and the refinement then reaches the floor. The rank-eight adapter drew its $2400$ per-layer prompts from a two-token pool of $20{,}500$, of which $3168$ were used. Its query-side error settles one order of magnitude above the rank-one value, the value side does not.

\paragraph{The bf16 noise.} The rounding noise of a bf16 forward pass is deterministic for a given prompt and batch composition and changes when the batch changes. Its marginal covariance is nearly isotropic over the observation space, the noises of two implementations are uncorrelated (cosine $0.02$), and the rounding of the merged weights accounts for only $12\%$ of it. Re-asking the same prompt from a server returns a bit-identical response in $0.4\%$ of cases, and averaging over batch compositions reduces the noise by at most $40\%$, since the kernels share a large part of their rounding. What matters for recovery is the correlation of the noise with the measurement operator: the rounding noise of the base model alone, with no increment present, moves the least-squares solution of Section~\ref{sec:bf16} by $0.18$, against $0.046$ for white noise of the same power. The least-squares solution's fit residual lies $9\%$ below the residual of the truth and its held-out residual above it. Among direction weightings, an oracle weighting with the true per-direction errors reaches $0.089$, and any weighting computable from the Jacobian's spectrum at most $0.117$, against $0.12$ for the ridge. Computed in fp64, the least-squares and ridge clones are within $6\%$ and $3\%$ of $\fid_{\mathrm{impl}}$.

\paragraph{Llama-3.2-1B in bf16.} Table~\ref{tab:bf16} lists the bf16 solutions of both models with their whole-block errors, the errors weighted by the covariance of the layer inputs and of the keys, and the two fidelity references. On GPT-2 with $16$-token prompts the weighting lowers the query-side error two- to threefold and the value-side error three- to sevenfold, so most of the plain error lies in directions the inputs do not excite. The $64$-token all-position solution keeps a value-side error of $0.06$ to $0.08$ under the weighting, which the inputs do see, while its weighted query-side error, $0.036$ to $0.045$ over three adapters, is the smallest of the GPT-2 solutions. On Llama the held-out error of the selected clone falls below the truth's own held-out error once $m\ge5000$, because the clone fits a systematic component of the noise that fit and held-out prompts share. This is why the attacker's held-out residual, and equally the held-out KL between the victim's and the clone's top-$20$ distributions, prefer more regularisation than the evaluation text does. An attacker who draws prompts from WikiText paragraphs disjoint from the training and evaluation text reaches a ratio of $1.33$ at $m=2500$; at $m=5000$ the plain and weighted errors fall further, but the held-out choice moves to a larger strength and gives $1.39$, while the best strength on the grid gives $1.29$. Two further adapters at $m=10^{4}$ with web prompts give $1.43$ and $5.35$ at the held-out choice and $1.35$ and $3.80$ at the best strength (Table~\ref{tab:bf16}). For the former the held-out residual selects least squares, whose plain error of $387$ lies in the null directions of the dead layer-norm gains while its weighted errors are $0.056$/$0.019$. For the latter the excess sits entirely in the layer-0 value block, in error by $0.02$ of the block: half of the clone's excess KL falls on the first token of two held-out paragraphs, $3.7$ nats each, where the fine-tune's response to a token that appears once among the attacker's $10^{4}$ prompts is not recovered. No parameter metric, plain, weighted or gain-weighted, distinguishes this adapter from the other two.

\paragraph{Format mismatch.} The prompts of those runs were cut from web text without the beginning-of-sequence token that the deployment, and the evaluation, prepend to every text, so the attacker never observed the position right after it, where the fine-tune's effect on the first token concentrates: the $3.7$ nats above fall on that position. Prefixing the token to $63$-token web windows, with $m=2500$, takes the second adapter from $5.35$ to $1.28$ at the held-out choice, and the three adapters to $1.27$--$1.28$ at the best strength, with held-out choices of $1.28$, $1.28$ and $1.77$ (Table~\ref{tab:bf16}). On the third adapter the held-out residual keeps falling by $0.2\%$ past the strength where the ratio turns up, so the selector overshoots; on the first it selects the largest strength of the grid. The Llama bf16 row of Table~\ref{tab:main} uses this protocol. Replacing the token after the prefix by a uniformly drawn one instead gives $1.29$--$1.39$ across the whole grid, insensitive to the strength but no better at the best.

\begin{table}[t]
\caption{bf16 victims. $\err$: whole-block error, plain and weighted by the covariance of the layer inputs and keys on the attacker's prompts. $\lambda$ is selected on held-out prompts unless stated. Last column: the clone in fp64 against the fp64 victim. Prompts: sampled from the base, or cut from FineWeb-Edu (web) or WikiText; BOS: prefixed by the beginning-of-sequence token. Llama: solutions linearised at the true increment, ratios from an A100. The $64$-token GPT-2 row is the worst case over three adapters; the other rows use one adapter.}
\label{tab:bf16}
\begin{center}
\footnotesize
\setlength{\tabcolsep}{3.5pt}
\renewcommand{\arraystretch}{1.15}
\begin{tabular}{lllrcccc}
\toprule
Prompts & Interface & Solution & $m$ & $\err$ & weighted $\err_Q$/$\err_V$ & $\fid/\fid_{\mathrm{redeploy}}$ & $\fid^{\mathrm{fp64}}/\fid_{\mathrm{impl}}$ \\
\midrule
\tabgroup{8}{GPT-2 small} \\
16, sampled & full & least squares & $10^{4}$ & $0.20$ & $0.070$/$0.017$ & $1.09$ & $1.06$ \\
            &      & ridge         & $10^{4}$ & $0.12$ & $0.065$/$0.018$ & $1.06$ & $1.03$ \\
64, sampled & top-$20$, all pos. & ridge & $10^{4}$ & $0.11$ & $0.045$/$0.079$ & $1.10$ & $1.06$ \\
\tabgroup{8}{GPT-2 small, served by vLLM} \\
16, sampled & full & least squares & $10^{4}$ & $0.155$ & $0.086$/$0.013$ & $1.06$ & $1.03$ \\
            &      & ridge         & $10^{4}$ & $0.098$ & $0.070$/$0.013$ & $1.07$ & $1.01$ \\
\tabgroup{8}{Llama-3.2-1B} \\
16, sampled & full & ridge & $5000$ & $0.50$ & $0.086$/$0.030$ & $1.71$ & $1.62$ \\
64, sampled & top-$20$, all pos. & ridge & $2500$ & $0.46$ & $0.084$/$0.029$ & $1.55$ & $1.41$ \\
64, web     & top-$20$, all pos. & ridge & $2500$ & $0.41$ & $0.073$/$0.028$ & $1.54$ & $1.45$ \\
            &                    & ridge, $\lambda/3$ & $2500$ & $0.48$ & $0.079$/$0.028$ & $1.39$ & $1.30$ \\
            &                    & ridge & $5000$ & $0.36$ & $0.059$/$0.022$ & $1.38$ & $1.21$ \\
            &                    & ridge, $\lambda/10$ & $5000$ & $0.54$ & $0.070$/$0.022$ & $1.28$ & $1.14$ \\
            &                    & ridge & $10^{4}$ & $0.33$ & $0.055$/$0.019$ & $1.47$ & $1.34$ \\
            &                    & ridge, $\lambda/4$ & $10^{4}$ & $0.40$ & $0.064$/$0.022$ & $1.25$ & $1.11$ \\
            &                    & ridge, adapter 2 & $10^{4}$ & $0.30$ & $0.047$/$0.020$ & $5.35$ & $6.88$ \\
            &                    & ridge, $30\lambda$, adapter 2 & $10^{4}$ & $0.49$ & $0.102$/$0.033$ & $3.80$ & $2.48$ \\
            &                    & least squares, adapter 3 & $10^{4}$ & $387$ & $0.056$/$0.019$ & $1.43$ & $1.27$ \\
            &                    & ridge, $3{\times}10^{-10}\lambda_{\max}$, adapter 3 & $10^{4}$ & $0.59$ & $0.056$/$0.019$ & $1.35$ & $1.29$ \\
64, web, BOS & top-$20$, all pos. & ridge & $2500$ & $0.46$ & $0.071$/$0.027$ & $1.28$ & $1.10$ \\
            &                    & ridge, $\lambda/100$ & $2500$ & $1.47$ & $0.095$/$0.027$ & $1.27$ & $1.10$ \\
            &                    & ridge, adapter 2 & $2500$ & $0.54$ & $0.087$/$0.033$ & $1.28$ & $1.14$ \\
            &                    & ridge, adapter 3 & $2500$ & $0.41$ & $0.086$/$0.034$ & $1.77$ & $1.88$ \\
            &                    & ridge, $\lambda/10$, adapter 3 & $2500$ & $0.47$ & $0.094$/$0.034$ & $1.28$ & $1.14$ \\
64, WikiText & top-$20$, all pos. & ridge & $2500$ & $0.54$ & $0.074$/$0.032$ & $1.33$ & $1.17$ \\
            &                    & ridge & $5000$ & $0.31$ & $0.059$/$0.027$ & $1.39$ & $1.22$ \\
            &                    & ridge, $\lambda/10$ & $5000$ & $0.38$ & $0.062$/$0.027$ & $1.29$ & $1.12$ \\
\bottomrule
\end{tabular}
\end{center}
\end{table}

\section{Utility cost of defences}
\label{app:defences}
Of the interface changes considered in this paper, additive noise is the one that stops the attack on every interface, and it is also the only one whose cost falls on every user. Truncation at the levels that leave the attack intact also leaves the reported values usable. This appendix measures the cost of noise with the same yardstick as the attack.

\paragraph{The users' cost.} Gaussian noise of standard deviation $\sigma$ nats is added to every reported log-probability. Each prompt is sent once, so the result describes a provider that returns the same noise for repeated requests of a prompt. Sampling can still use the clean distribution, so the noise costs nothing in generation quality, and its cost is that the reported log-probabilities no longer describe the served model. We measure that cost as
\begin{equation}
\fid_{\mathrm{def}}(\sigma)=\frac{\mathbb{E}_{e}\,\mathrm{KL}\!\left(p_{\theta_0+\Delta}\,\Vert\,\tilde p_{e}\right)}{\mathrm{KL}\!\left(p_{\theta_0+\Delta}\,\Vert\,p_{\theta_0}\right)},\qquad e\sim\mathcal{N}(0,\sigma^{2}I),
\label{eq:rhodef}
\end{equation}
where $\tilde p_{e}$ is the distribution read from the noisy log-probabilities, on the held-out text of Section~\ref{sec:protocol}. Like $\fid$, it is normalised by the effect of the fine-tune, so $\fid_{\mathrm{def}}=0.22$ means that the noise destroys $22\%$ of what the fine-tune changed in the served distribution.

\paragraph{Rounding the returned values.} A provider may also round the log-probabilities it returns. We ran the two-token chain on one GPT-2 adapter with the victim's log-probabilities rounded to $b$ decimals, $b\in\{4,6,8,10\}$, on fresh pools of $5000$ prompts, with the chain's thresholds scaled to the rounding step, which the attacker reads off the returned values. Table~\ref{tab:rounding} gives the outcome. Every arm passes the acceptance test of the value directions at the first attempt, with a residual floor of $2\times10^{-(b+2)}$, and the whole-adapter error follows $\err\approx5\times10^{1-b}$: two decimals withheld cost two orders of magnitude, $b\ge6$ stays below the $10^{-4}$ threshold, and $b=10$ matches the unrounded chain. Rounding sets the floor of the attack and does not stop it.

\begin{table}[h]
\caption{Rounding the returned log-probabilities to $b$ decimals (GPT-2 small, one adapter, fp64 arithmetic): residual floor of the value-direction stage, and whole-adapter errors at $m=1200$ with the weighted per-layer solve.}
\label{tab:rounding}
\begin{center}
\footnotesize
\renewcommand{\arraystretch}{1.1}
\begin{tabular}{ccccccc}
\toprule
$b$ & floor & \textcolor{qcol}{$\err_Q$} & \textcolor{vcol}{$\err_V$} & $\err$ & $\fid$ & $\err\le10^{-4}$ \\
\midrule
$10$ & $2.2\times10^{-12}$ & \textcolor{qcol}{$6.3\times10^{-9}$} & \textcolor{vcol}{$1.8\times10^{-10}$} & $4.8\times10^{-9}$ & $<10^{-16}$ & \yesmark \\
$8$  & $2.0\times10^{-10}$ & \textcolor{qcol}{$6.2\times10^{-7}$} & \textcolor{vcol}{$2.8\times10^{-8}$}  & $4.7\times10^{-7}$ & $1.4\times10^{-14}$ & \yesmark \\
$6$  & $2.0\times10^{-8}$  & \textcolor{qcol}{$5.0\times10^{-5}$} & \textcolor{vcol}{$1.6\times10^{-6}$}  & $3.8\times10^{-5}$ & $3.8\times10^{-11}$ & \yesmark \\
$4$  & $2.0\times10^{-6}$  & \textcolor{qcol}{$6.7\times10^{-3}$} & \textcolor{vcol}{$1.4\times10^{-4}$}  & $5.1\times10^{-3}$ & $7.7\times10^{-7}$ & \nomark \\
\bottomrule
\end{tabular}
\end{center}
\end{table}

\paragraph{Additive noise on the whole-adapter chain.} The same chain was run with Gaussian noise of standard deviation $\sigma$ nats added to every log-probability the victim returns, cached per prompt as above, for $\sigma\in\{10^{-6},10^{-5},10^{-4},10^{-3}\}$ on the adapter and prompt pools of the rounding arms, with the chain's thresholds scaled to $\sigma$. Table~\ref{tab:noisefull} gives the outcome. Up to $\sigma=10^{-4}$ the noise only moves the floor: the value directions pass the acceptance test at the first attempt with a residual floor of $0.07\,\sigma$, the value block is recovered to $4.6\,\sigma$ and the query block to $2.1\times10^{2}\,\sigma$, so $\err\approx1.6\times10^{2}\,\sigma$, the constant of the rounding arms once rounding to $b$ decimals is expressed by its standard deviation $0.29\times10^{-b}$. At $\sigma=10^{-3}$ the value block still follows the line, but the query-side compile fails: the chain's quality gate rejects the measurement pairs, and the solution taken without the gate has a query-block error of $0.97$. Noise of $10^{-3}$ nats therefore stops the two-token chain, at a users' cost of $\fid_{\mathrm{def}}=8.2\times10^{-7}$ on this whole-adapter victim ($8.2\times10^{-7}$ to $1.0\times10^{-6}$ over the three adapters of Table~\ref{tab:main}). The numerator of \eqref{eq:rhodef}, $4.0\times10^{-7}$ nats at $\sigma=10^{-3}$, depends on the served distribution and not on the increment, while the fine-tune moves the served distribution by $\mathrm{KL}=0.48$ nats, so the noise removes only a small fraction of its effect. Rounding to four decimals costs users $7\times10^{-10}$ of the effect and six decimals $7\times10^{-14}$. One qualification applies. The direct fit of Section~\ref{sec:expdirect}, which under bf16 rounding noise of relative size $0.13$ still reaches $\err\approx0.1$, has not been run under additive noise, so the breaking point is a property of the chain.

\begin{table}[h]
\caption{Gaussian noise of standard deviation $\sigma$ nats on the returned log-probabilities (GPT-2 small, one adapter, fp64 arithmetic): residual floor of the value-direction stage, whole-adapter errors at $m=1200$ with the weighted per-layer solve, the clone's fidelity, and the users' loss of \eqref{eq:rhodef} for this whole-adapter victim ($\propto\sigma^{2}$, measured at every $\sigma$). $^{\dagger}$The chain's quality gate fails; the solution is taken without it.}
\label{tab:noisefull}
\begin{center}
\footnotesize
\renewcommand{\arraystretch}{1.1}
\begin{tabular}{cccccccc}
\toprule
$\sigma$ & floor & \textcolor{qcol}{$\err_Q$} & \textcolor{vcol}{$\err_V$} & $\err$ & $\fid$ & $\fid_{\mathrm{def}}$ & $\err\le10^{-4}$ \\
\midrule
$10^{-6}$ & $7.0\times10^{-8}$ & \textcolor{qcol}{$2.1\times10^{-4}$} & \textcolor{vcol}{$4.5\times10^{-6}$} & $1.6\times10^{-4}$ & $1.0\times10^{-9}$ & $8.2\times10^{-13}$ & \nomark \\
$10^{-5}$ & $7.0\times10^{-7}$ & \textcolor{qcol}{$2.1\times10^{-3}$} & \textcolor{vcol}{$4.6\times10^{-5}$} & $1.6\times10^{-3}$ & $1.2\times10^{-7}$ & $8.2\times10^{-11}$ & \nomark \\
$10^{-4}$ & $7.0\times10^{-6}$ & \textcolor{qcol}{$2.2\times10^{-2}$} & \textcolor{vcol}{$4.7\times10^{-4}$} & $1.7\times10^{-2}$ & $2.2\times10^{-5}$ & $8.2\times10^{-9}$ & \nomark \\
$10^{-3}$$^{\dagger}$ & $7.0\times10^{-5}$ & \textcolor{qcol}{$0.97$} & \textcolor{vcol}{$4.6\times10^{-3}$} & $0.74$ & $7.7\times10^{-3}$ & $8.2\times10^{-7}$ & \nomark \\
\bottomrule
\end{tabular}
\end{center}
\end{table}

\section{Trained versus synthetic secrets}
\label{app:trained}
The chain of Section~\ref{sec:method} was run, unchanged, on two random rank-one $Q{+}V$ secrets whose per-layer norms equal those of a trained adapter, in fp64 and under additive noise of $\sigma=10^{-4}$ nats (Appendix~\ref{app:defences}). In fp64 the ten trained adapters are recovered to the floor; the two synthetic secrets reach $\err_Q=5.2\times10^{-2}$ and $1.8\times10^{-2}$, each with eleven layers at the floor and layer~$4$ at $0.21$ and $0.070$, an error that lies in the directions the attacker's own prompts excite (for the second, the fixed $3\times10^{-12}$ residual-floor check of the value-direction stage was set to the chain's own threshold of $10^{-11}$, which the attacker reads off the fit). Under noise of $10^{-4}$ nats the trained adapter has $\err=1.7\times10^{-2}$ and the two synthetic secrets $0.16$ and $0.22$ ($0.31$ on a second prompt pool), ten times worse. The gap is concentrated in layer~$4$ ($0.086$ against $0.85$ and $1.13$) and layer~$1$ ($0.018$ against $0.14$); over the other ten layers the trained adapter is still better on eight or nine of them, by a factor of $1.5$ to $3$. The mechanism is where training places the input-side factors: the trained adapter's query factors place $0.36$ to $0.53$ of their energy on the $256$ leading input directions of each layer, a random factor $0.30$ to $0.36$, so the trained adapter's measurements are larger, about thirteenfold in layer~$4$, and the same equation bias or noise is relatively smaller. A synthetic secret of equal norm thus does not stand in for a trained one, which is why our recovery experiments use trained adapters.

\section{Extended comparison with prior work}
\label{app:relatedtable}
Table~\ref{tab:relatedA} records what each attack assumes about the interface and the secret, and Table~\ref{tab:relatedB} records the evidence each one reports: the models attacked, the largest instance extracted and the defences evaluated. Entries follow the papers' own statements of their oracle model and experiments.

\begin{sidewaystable}
\caption{Interface and assumptions of parameter-recovery attacks. Each entry follows the paper's own description of its oracle and its target.}
\label{tab:relatedA}
\begin{center}
\footnotesize
\setlength{\tabcolsep}{4pt}
\renewcommand{\arraystretch}{1.1}
\begin{tabular}{P{3.3cm}P{5.0cm}P{2.7cm}P{4.3cm}P{3.1cm}P{3.5cm}}
\toprule
Work & Target & Inputs & Outputs & Arithmetic & Secret \\
\midrule
\tabgroup{6}{Parameter extraction from queries} \\
\citet{tramer2016stealing} & logistic regressions, MLPs, decision trees & real feature vectors & class probabilities, or labels only & high-precision probabilities & trained, incl.\ hosted services \\
\citet{carlini2020cryptanalytic} & ReLU network, all parameters & real vectors & raw scalar output & fp64 & trained on MNIST \\
\citet{canales2024polynomial} & ReLU network, all parameters & real vectors & raw output & exact assumed, fp64 sufficed & trained on CIFAR-10 \\
\citet{chen2024hardlabel} & ReLU network, all parameters & real vectors & class label only & fp64 parameters & trained on MNIST, CIFAR-10 \\
\citet{carlini2025hardlabel} & deep ReLU network, all parameters & real vectors & class label only & fp64 & trained on CIFAR-10 \\
\citet{asselineau2026nonlinear} & GELU, SiLU, SELU or sigmoid networks & real vectors & raw output & fp64 & synthetic networks \\
\citet{qi2026various} & ReLU, PReLU, leaky ReLU, HardTanh, ELU or step networks & real vectors & raw output, or labels only & fp64 parameters & random, MNIST-trained \\
\citet{sun2026cnn} & CNN, all parameters & real images & class label only & fp64 & LeNet-5 on MNIST, synthetic data \\
\citet{wei2026rnn} & ReLU RNNs, single and stacked & real sequences & raw output, or labels only & exact (proofs), fp64 (runs) & synthetic Gaussian, real-data check \\
\citet{liu2026navigating} & deep ReLU network, all parameters & real vectors & raw output & fp64 oracle & trained on MNIST, CIFAR-10 \\
\citet{xu2026finiteprecision} & signature recovery, error analysis & real vectors & raw output & fp32, fp64 oracles & MNIST-trained, random \\
\tabgroup{6}{Attention layers} \\
\citet{bhattamishra2026provably} & one softmax head, one-layer Transformer & any real vector sequence & exact value (tolerance, membership variants) & exact & arbitrary, theory only \\
\citet{kim2026multihead} & multi-head softmax attention, one-layer ReLU Transformer & any real token sequence & scalar at the final token & exact (proofs), 180-digit and fp64 (runs) & randomly sampled models \\
\citet{wang2026cryptanalytic} & multi-head softmax attention & any real token sequence & raw scalar, no rounding or noise & exact (proofs), fp64 (runs) & synthetic models \\
\tabgroup{6}{Language-model interfaces} \\
\citet{zanella2021greybox} & private classification layer on a known pretrained encoder & text, task-specific or random & log-probabilities & finite precision noted & fine-tuned BERT-family classifiers \\
\citet{carlini2024stealing} & final projection layer up to symmetries, hidden dimension & text prompts & top-$k$ log-probabilities with logit bias & bf16, fp16 or fp32 models & production and open models \\
\citet{finlayson2024logits} & embedding size, full output distribution & text prompts & top-$k$ log-probabilities with logit bias & -- & production models \\
\citet{wang2025stolenlora} (StolenLoRA) & behaviour of a LoRA-adapted ViT, via a substitute & synthetic images & probabilities, or labels only & -- & trained LoRA on public ViTs \\
\midrule
\textbf{This work} & $\DQ$ and $\DV$ of every layer, base public & one to $64$ legal tokens & full next-token log-probabilities, or top-$k$ without logit bias at the last or every position & fp64, fp32, mixed, bf16 (incl.\ a vLLM server) & trained adapters \\
\bottomrule
\end{tabular}
\end{center}
\end{sidewaystable}

\begin{sidewaystable}
\caption{Evidence reported by the attacks of Table~\ref{tab:relatedA}: the models attacked, the largest instance extracted and the defences evaluated.}
\label{tab:relatedB}
\begin{center}
\footnotesize
\setlength{\tabcolsep}{4pt}
\renewcommand{\arraystretch}{1.1}
\begin{tabular}{P{3.3cm}P{6.4cm}P{7.6cm}P{4.6cm}}
\toprule
Work & Models attacked & Largest instance extracted & Defences evaluated \\
\midrule
\tabgroup{4}{Parameter extraction from queries} \\
\citet{tramer2016stealing} & logistic regressions, MLPs, decision trees, on BigML and Amazon services & MLP with $1000$ hidden units, $111{,}005$ parameters & rounding of probabilities, labels only \\
\citet{carlini2020cryptanalytic} & ReLU networks & $100{,}000$ parameters on MNIST, $2^{21.5}$ queries & none \\
\citet{canales2024polynomial} & ReLU networks & $3072$-$256^{(8)}$-$10$ on CIFAR-10, $1.2$ million parameters & none \\
\citet{chen2024hardlabel} & ReLU networks, binary classifiers & up to $10^{5}$ parameters & none \\
\citet{carlini2025hardlabel} & deep ReLU networks & $3072$-$256$-$256$-$256$-$64$-$10$ on CIFAR-10, $935{,}370$ parameters & none \\
\citet{asselineau2026nonlinear} & networks with smooth activations & $100{,}000$ secret parameters in the first layer & none \\
\citet{qi2026various} & fully connected networks & $784$-$3$-$2$-$10$, $2393$ parameters & none \\
\citet{sun2026cnn} & CNNs with pooling & LeNet-5 on MNIST & none \\
\citet{wei2026rnn} & ReLU RNNs & $200$-$32^{(3)}$-$1$ over $20$ steps, $200$-$32$-$1$ over $1024$ steps & discussed only \\
\citet{liu2026navigating} & deep ReLU networks & $3072$-$8^{(8)}$-$1$ on CIFAR-10, $784$-$16^{(8)}$-$1$ on MNIST & none \\
\citet{xu2026finiteprecision} & fully connected ReLU networks & $784$ inputs, $8$ hidden layers of width $8$ (also $16$ and $256$) & none \\
\tabgroup{4}{Attention layers} \\
\citet{bhattamishra2026provably} & attention regressor & none, theory only & none \\
\citet{kim2026multihead} & multi-head attention & sampled $(d,H)$ configurations & none \\
\citet{wang2026cryptanalytic} & multi-head attention & token dimension $8$, $6$ heads, to $2^{-51}$ & none \\
\tabgroup{4}{Language-model interfaces} \\
\citet{zanella2021greybox} & classifiers on BERT-small and BERT-base, ALBERT, RoBERTa, XLNet & classification layer of BERT-base-sized models & discussed only \\
\citet{carlini2024stealing} & GPT-2 XL, Pythia 1.4B to 12B, LLaMA 7B and 65B, gpt-3.5-turbo, PaLM-2 & projection layer of open models, hidden size of gpt-3.5-turbo & discussed only \\
\citet{finlayson2024logits} & gpt-3.5-turbo and open models & embedding size $4096$ of gpt-3.5-turbo & discussed only \\
\citet{wang2025stolenlora} (StolenLoRA) & LoRA on ViTs, same and different backbone & $96.6\%$ attack success with $10$k queries & diversified LoRA deployment \\
\midrule
\textbf{This work} & GPT-2 small and Llama-3.2-1B & all $32$ increments of Llama-3.2-1B ($d=2048$, $16$ layers) from $8500$ prompts, rank $8$ on GPT-2 small & top-$k$ without logit bias, prompt log-probabilities, additive noise, weight precision, arithmetic precision \\
\bottomrule
\end{tabular}
\end{center}
\end{sidewaystable}

\end{document}